\documentclass[11pt]{article}

  \usepackage[T1]{fontenc}
  \usepackage[utf8]{inputenc}
  \usepackage{lmodern}
  \usepackage[margin=1in]{geometry}
  \usepackage{microtype}
  \usepackage{graphicx}
  \usepackage{amsmath,amssymb,amsthm,mathtools}
  \usepackage{booktabs}
  \usepackage{multirow}
  \usepackage{array}
  \usepackage{enumitem}
  \usepackage{algorithm}
  \usepackage{algorithmic}
  \usepackage[font=small,labelfont=bf]{caption}
  \usepackage{subcaption}
  \usepackage{float}
  \usepackage{placeins}
  \usepackage{titletoc}
  \usepackage[round,sort&compress]{natbib}
  \usepackage[table]{xcolor}
  \definecolor{LinkColor}{rgb}{0.10,0.40,0.75}
  \definecolor{CiteColor}{rgb}{0.70,0.25,0.20}
  \definecolor{UrlColor}{rgb}{0.20,0.50,0.50}
  \usepackage{xurl}
  \usepackage[colorlinks=true,linkcolor=LinkColor,citecolor=CiteColor,urlcolor=UrlColor,breaklinks=true]{hyperref}
  \hypersetup{
    pdftitle={Towards Optimal Quality--Speed Trade-off: The Spectral Geometry of Parallel Decoding in Masked Diffusion Language Models},
    pdfauthor={Chiwun Yang and Xiaoyu Li}
  }

\definecolor{oursbg}{HTML}{EEF4F9}

  \newcommand{\preprintonly}[1]{#1}
  \newcommand{\figonecolwidth}{0.66\textwidth}
  \newcommand{\tabonecolwidth}{0.78\textwidth}

\newcommand{\methodfree}{\textsc{HorizonDP}}
\newcommand{\methodres}{\textsc{LastTouch}}

\newcommand{\Sec}[1]{Section~\ref{#1}}
\newcommand{\Thm}[1]{Theorem~\ref{#1}}
\newcommand{\Prop}[1]{Proposition~\ref{#1}}
\newcommand{\Lem}[1]{Lemma~\ref{#1}}
\newcommand{\Fig}[1]{Figure~\ref{#1}}
\newcommand{\Tab}[1]{Table~\ref{#1}}
\newcommand{\Alg}[1]{Algorithm~\ref{#1}}
\newcommand{\App}[1]{Appendix~\ref{#1}}

\newcommand{\pmerr}[1]{{\tiny$\pm$#1}}

\newcommand{\calH}{\mathcal{H}}
\newcommand{\calT}{\mathcal{T}}
\newcommand{\calF}{\mathcal{F}}

\newcommand{\calC}{\mathcal{C}}
\newcommand{\calA}{\mathcal{A}}
\newcommand{\calE}{\mathcal{E}}
\newcommand{\calK}{\mathcal{K}}
\newcommand{\KL}{\mathrm{KL}}
\newcommand{\TC}{\mathrm{TC}}
\newcommand{\EE}{\mathbb{E}}

\newcommand{\ones}{\mathbf{1}}
\newcommand{\masktok}{\texttt{[MASK]}}
\newcommand{\blk}{\mathrm{blk}}
\newcommand{\orc}{\mathrm{orc}}

\newtheorem{theorem}{Theorem}
\newtheorem{proposition}{Proposition}
\newtheorem{lemma}{Lemma}

\title{Towards Optimal Quality--Speed Trade-off: The Spectral Geometry of Parallel Decoding in Masked Diffusion Language Models}

\author{%
  Chiwun Yang\thanks{City University of Hong Kong. \href{mailto:christiannyang37@gmail.com}{\texttt{christiannyang37@gmail.com}}.}%
  \and
  Xiaoyu Li\thanks{University of New South Wales. \href{mailto:7.xiaoyu.li@gmail.com}{\texttt{7.xiaoyu.li@gmail.com}}.}%
}
\date{}

\begin{document}
\maketitle

\begin{abstract}
Masked diffusion language models unmask multiple tokens per forward pass, yet parallel decoding breaks reasoning and code whenever coupled tokens commit simultaneously.
Using the Efron--Stein interaction decomposition, we prove that parallel distortion equals to second order the energy of token groups whose latest-revealed members tie in the same round, and that merging rounds in time creates those exact spatial ties.
On a switching-edge family with state-dependent conditioning, every static schedule suffers a linear round gap against adaptive last-touch reservation, while unguarded early self-fills cross a sharp Brier reliability threshold even as raw predictive KL stays strictly positive.
Counterfactual probing on \texttt{Dream-7B} and \texttt{LLaDA-8B} uncovers a matching raw-KL versus Brier inversion across split policies, showing why dependency signals must pair with reliability gating.
Guided by these principles, we introduce \textbf{\methodres{}}, a training-free decoder combining reliability-gated value-sensitive influence with last-touch reservation that advances the quality--latency frontier across mathematical reasoning and code generation.

\end{abstract}

\section{Introduction}
\label{sec:intro}

Autoregressive language models generate strictly one token per forward pass, tying latency directly to output length.
Masked diffusion language models (MDLMs) break this bottleneck by predicting every remaining \masktok{} position in parallel and unmasking subsets over multiple rounds \citep{hoogeboom2022ardm,lou2024discrete,sahoo2024simple,shi2024md4,arriola2025block}, scaling to strong mathematical reasoning and code generation \citep{gao2023pal} in \texttt{LLaDA} \citep{nie2025llada,nie2025scaling}, \texttt{Dream} \citep{ye2025dream}, \texttt{Seed Diffusion} \citep{song2025seed}, and commercial deployments \citep{khanna2025mercury}.
Yet parallel unmasking remains fragile: revealing several tokens together works on routine phrasing, then abruptly breaks arithmetic or syntax whenever interdependent tokens commit simultaneously.

Training-free decoders tackle this failure from two angles.
Uncertainty samplers such as Fast-dLLM \citep{wu2025fastdllm} and EB-Sampler \citep{benhamu2025eb} commit tokens crossing a confidence threshold or a ranked-prefix joint entropy budget, adapting step counts freely while still unmasking interdependent tokens together (analogous to adaptive draft lengths in blockwise autoregressive decoding \citep{stern2018blockwise}).
Remasking schemes such as ReMDM \citep{wang2025remdm} revisit uncertain sites iteratively, whereas dependency-aware schedulers add spatial spacing or attention penalties, including dilated grids in DUS and CB+Spacing \citep{luxembourg2026plan}, attention conflict graphs in DAPD \citep{kim2026dapd}, CLAD \citep{qi2026clad}, and GRID \citep{mendelman2026grid}, and directional uncertainty-weighted reranking in ADAS \citep{sahin2026adas}.
Yet these rules still rely on static one-dimensional spacing, symmetric pair separation, or penalties that vanish whenever an already-selected source token is confident.

\begin{figure}[t]
  \centering
  \includegraphics[width=\figonecolwidth]{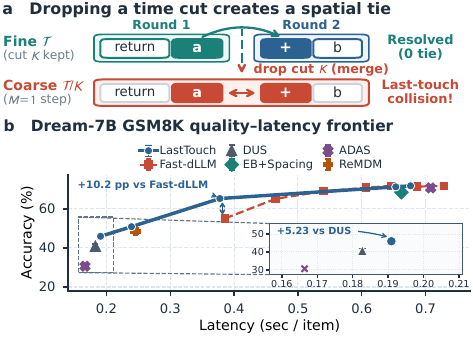}
  \vspace{-5pt}
  \caption{\textbf{Last-touch geometry and quality--latency frontier.}
  \textbf{(a)}~Dropping time cut $K$ merges coupled tokens into the same final round (\Thm{thm:temporal}); reserving one token lets it condition on reliable revealed context.
  \textbf{(b)}~On \texttt{Dream-7B} GSM8K (mean $\pm 1$ SE), \methodres{} advances the quality--latency frontier over DUS, ADAS, ReMDM, EB+Spacing, and Fast-dLLM, with inset magnifying the ultra-fast regime.}
  \label{fig:teaser}
  \vspace{-5pt}
\end{figure}

We argue that parallel decoding hinges on a sharper, asymmetric question: \emph{given one remaining forward pass, which uncertain tokens should wait to absorb information from which reliable early commits?}
When unmasking \texttt{return a + b} (\Fig{fig:teaser}a), revealing \texttt{a} before \texttt{+} preserves their coupling; committing both in the same final round destroys it.
Through the Efron--Stein decomposition \citep{efron1981jackknife,odonnell2021analysis}, we prove that this last-touch geometry governs both spatial schedules and temporal step compression\preprintonly{, complementing recent theoretical analyses of shortcut diffusion \citep{chen2025homo}, spectral resource trade-offs in language prediction \citep{yang2026spectrum}, attention and value-channel geometry in Transformer inference \citep{yang2026beyondsparse,li2027valuechannels,li2027readdepth,xiong2025parallelcomp}, and statistical recalibration limits \citep{li2026recalibrating}}.
It also exposes two structural failure modes missed by static heuristics: state-dependent conditioning separates adaptive reservation from every static schedule by a linear round gap, and committing an unreliable token degrades calibration error even while raw predictive KL stays strictly positive.

\subsection*{Our Contributions}
\begin{itemize}[leftmargin=*,itemsep=0.2ex,topsep=0.2ex,parsep=0pt]
  \item \textbf{Spatial last-touch law and adaptive separation (\Sec{sec:spatial}, \Thm{thm:spatial}--\ref{thm:adaptive-sep}).}
  Forward and reverse parallel KL share the exact second-order energy of final-round ties, vanishing iff the schedule forms a unique-maximum coloring \citep{cheilaris2012unique}.
  Under state-dependent conditioning, every static schedule suffers positive collision divergence on a switching-edge block, whereas adaptive last-touch reservation eliminates collisions in constant rounds.

  \item \textbf{Temporal coalescing bridge and reliability threshold (\Sec{sec:temporal}, \Thm{thm:temporal}, \Prop{prop:selffill-phase}).}
  Zero-order holding uniquely minimizes forward KL over causal predictors, and merging rounds in time pays the exact energy of newly created last-touch ties, which is discrete convex for fixed orders via Monge inequalities \citep{yao1980efficient} yet non-convex under global reordering.
  Furthermore, unguarded early self-fills worsen scalar Brier loss past a sharp error cutoff even as raw KL stays positive, motivating linear reliability weighting.

  \item \textbf{Counterfactual diagnosis and \methodres{} (\Sec{sec:method}--\ref{sec:experiments}).}
  Counterfactual probing on \texttt{Dream-7B} and \texttt{LLaDA-8B} uncovers a universal raw-KL versus Brier inversion across split policies, demonstrating that ungated coupling degrades calibration whereas value-sensitive influence in late internal layers mitigates harm over raw attention and distance heuristics.
  Combining reliability gating with value-sensitive last-touch reservation in \textbf{\methodres{}} (\methodres{}-Group and \methodres{}-Pair) advances the quality--latency frontier across training-free baselines on mathematical reasoning and code generation on both architectures.
\end{itemize}

\section{Spatial Spectral Geometry of Parallel Decoding}
\label{sec:spatial}

Why can an MDLM unmask some token pairs simultaneously with virtually no quality loss, whereas revealing another equally confident pair derails the sequence?
In \texttt{return a + b} (\Fig{fig:teaser}a), revealing \texttt{a} before \texttt{+} lets the model capture their joint dependence exactly; sampling both in the same round drops their coupling.
We summarize the spatial geometry behind this phenomenon informally here and defer formal statements and complete proofs to \App{app:proofs} and \App{app:cond-proofs}.

\paragraph{Collision error and last-touch ties.}
An ordered parallel schedule $\calT = (U_1, \dots, U_T)$ partitions token positions $[n]$ into rounds with revelation times $\tau(i) = t \iff i \in U_t$ and prefixes $P_{t-1} = \bigcup_{u<t} U_u$.
Sampling all tokens in $U_t$ independently given $X_{P_{t-1}}$ yields an exact KL chain-rule split \citep{cover2006elements,ou2025radd,benhamu2025eb}:
\begin{equation*}
\begin{aligned}
\KL(P \,\Vert\, \widehat{Q}_{\calT})
&= \underbrace{\textstyle\sum_{t=1}^T \EE_P[\TC_P(X_{U_t} \mid X_{P_{t-1}})]}_{\TC_0(\calT):\;\text{structural collision error}} \\
&\quad + \text{on-trajectory model error},
\end{aligned}
\end{equation*}
where $\TC_P$ is conditional total correlation \citep{watanabe1960correlation}.
To see which dependencies drive $\TC_0(\calT)$, consider weak-coupling exponential tilts $P_\varepsilon(x) \propto \exp(\varepsilon f(x))\,\nu(x)$ \citep{amari2001hierarchy,wainwright2008graphical} and expand the potential into its orthogonal Efron--Stein token-group interactions $f = \sum_{e \subseteq [n]} f_e$ with group energies $a_e = \|f_e\|_{L^2(\nu)}^2$ \citep{hoeffding1948class,efron1981jackknife,odonnell2021analysis}.
A group $e$ ($|e| \ge 2$) suffers a \emph{last-touch tie} ($e \in \calC_\tau$) iff at least two of its tokens unmask together in its final round; otherwise, its single latest token conditions on all remaining members and absorbs the interaction cleanly.
Let $E_{\calT}(f) = \sum_{e \in \calC_\tau} a_e$ be the total energy of tied groups.

\begin{theorem}[Spatial last-touch law, informal]
\label{thm:spatial}
Under weak coupling ($\varepsilon \to 0$), both forward and reverse parallel KL equal $\tfrac{\varepsilon^2}{2}\, E_{\calT}(f) + O(|\varepsilon|^3)$: parallel decoding drops precisely the energy of interaction groups whose latest-revealed members tie in the same round.
Second-order distortion vanishes iff every active interaction group has a unique latest token (a unique-maximum coloring \citep{cheilaris2012unique}), which contiguous intervals achieve in $\lceil\log_2(n{+}1)\rceil$ non-adjacent rounds.
\emph{(Formal statement and proof in \App{app:proofs}, \Thm{thm:spatial-formal}.)}
\end{theorem}

\paragraph{Why static grids fail under conditional coupling.}
\Thm{thm:spatial} explains fixed-schedule separations such as a path versus a triangle and two-round $k$-body parity (\App{app:proofs}), yet during real generation revealing a token turns downstream interactions on or off dynamically.
Once a prefix $X_A = x_A$ is fixed, higher-order terms can cancel or activate pairwise couplings on the fly, opening a linear gap between every fixed grid and an adaptive decoder.

\begin{theorem}[Static-vs.-adaptive separation, informal]
\label{thm:adaptive-sep}
For every block size $B \ge 3$, there exists a switching-edge distribution where an initial selector token activates one hidden coupled pair inside $[B]$ such that every static schedule with $T \le B$ rounds suffers strictly positive collision error ($\TC_0(\calT) > 0$), forcing $B{+}1$ rounds for static exactness.
In contrast, an adaptive decoder that reads the selector and reserves only one member of the active pair eliminates collisions in $3$ rounds.
\emph{(Formal statement and proof in \App{app:cond-proofs}, \Thm{thm:adaptive-sep-formal}.)}
\end{theorem}

\section{From Spatial Ties to Temporal Compression}
\label{sec:temporal}

Practical decoding must compress a multi-round trajectory into fewer model evaluations $M \le T$ along a continuous quality--speed frontier.
We link temporal step compression directly to the spatial last-touch ties of \Sec{sec:spatial}, rule out naive logit extrapolation for an exact oracle, and derive the reliability cutoff where an early self-fill begins to harm calibration.

\paragraph{Coarsening a schedule in time.}
Compressing a $T$-round schedule $\calT$ into $M \le T$ model calls keeps $M{-}1$ interior time cuts $K = \{\tau_1, \dots, \tau_{M-1}\}$, merging intermediate rounds into coarse batches $\calT/K$ evaluated only at the knot prefixes.
Whenever a dropped cut merges two rounds that previously separated a coupled token group's second-latest and latest positions, that group collapses into a new spatial last-touch tie (\Fig{fig:teaser}a).

\begin{theorem}[Spatial--temporal coalescing bridge, informal]
\label{thm:temporal}
For any full-support distribution $P$, schedule $\calT$, and $M$-step temporal coarsening $\calT/K$:
\begin{enumerate}[label=(\roman*),nosep,leftmargin=*]
  \item \emph{Zero-order holding is KL-optimal:} Forward KL splits into base collision error, interval coalescing cost, and predictor mismatch; holding the latest conditional distribution uniquely minimizes forward KL over all causal predictors, so extrapolating stale logits cannot improve an exact oracle.
  \item \emph{Merging rounds creates spatial ties:} Under weak coupling, dropping time cuts adds to second-order KL exactly the Efron--Stein energy of previously resolved groups whose latest two rounds merge into the same coarse batch.
  \item \emph{Fixed-order convexity vs.\ global non-convexity:} For a fixed unmasking order, minimum coarsening cost is discrete convex in step budget $M$ via Monge inequalities \citep{yao1980efficient,burkard1996monge}, so a scalar step penalty $\lambda \ge 0$ supports every $M$. Under free reordering, global non-convexity breaks linear scalarization even on five variables.
\end{enumerate}
\emph{(Formal statement, finite-state verification in \Fig{fig:theory}, and proof in \App{app:proofs}, \Thm{thm:temporal-formal}.)}
\end{theorem}

\paragraph{Self-fill reliability threshold.}
In real models, revealing a source token $X_j$ early writes its argmax self-fill $\hat{x}_j$ onto the canvas with error rate $\rho_j \approx 1 - p_{\max}(j)$ under calibrated confidence \citep{guo2017calibration}.
Evaluating a waiting receiver $X_i$ under strictly proper Brier calibration \citep{brier1950verification,gneiting2007proper} exposes a sharp cutoff separating helpful early conditioning from error propagation.

\begin{proposition}[Self-fill reliability threshold, informal]
\label{prop:selffill-phase}
For a binary dependency $X_j \to X_i$ with source error rate $\rho_j \in [0, \tfrac{1}{2}]$, committing an unguarded self-fill keeps raw predictive KL shift strictly positive for all $\rho_j$, yet worsens receiver Brier calibration relative to the uninformed baseline whenever $\rho_j > \tfrac{1}{4}$ (calibrated $p_{\max}(j) < 0.75$) and incurs strictly positive excess loss against the true masked marginal.
Linear reliability shrinkage $\alpha_j^\star = \max(0, 1 - 2\rho_j)$ uniquely minimizes expected Brier loss.
\emph{(Formal statement and proof in \App{app:cond-proofs}, \Prop{prop:selffill-phase-formal}.)}
\end{proposition}

\paragraph{From theory to decoder design.}
Together, \Sec{sec:spatial}--\ref{sec:temporal} pin down three design principles for training-free parallel decoding: commit from current posteriors rather than extrapolating stale logits (\Thm{thm:temporal}(i)); use live, state-dependent dependencies to choose which uncertain tokens wait as last-touch receivers (\Thm{thm:spatial}--\ref{thm:adaptive-sep}); and weight every committed source token by its reliability $\alpha_j^\star = \max(0, 1{-}2\rho_j)$ (\Prop{prop:selffill-phase}) so uncertain self-fills do not poison waiting receivers.

\section{From Theory to Decoder: Causal Influence and \methodres{}}
\label{sec:method}

\begin{figure}[t]
  \centering
  \includegraphics[width=\figonecolwidth]{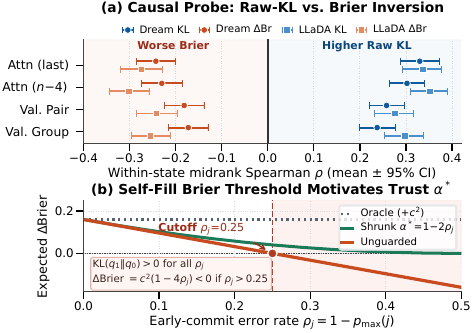}
  \vspace{-5pt}
  \caption{\textbf{Counterfactual split probe across \texttt{Dream-7B} and \texttt{LLaDA-8B}.}
  \textbf{(a)}~Within-state midrank Spearman correlations (mean $\pm 95\%$ prompt-clustered CI): every ungated coupling proxy tracks raw KL shift positively yet correlates strictly negatively with Brier gain.
  \textbf{(b)}~The scalar Brier threshold (\Prop{prop:selffill-phase}) explains this sign inversion and motivates reliability gating $\alpha_j^\star = \max(0, 1{-}2\rho_j)$.}
  \label{fig:stage-a}
  \vspace{-5pt}
\end{figure}

\Sec{sec:spatial}--\ref{sec:temporal} establish that parallel decoding should decide \emph{which uncertain tokens wait} using live, state-dependent dependencies (\Thm{thm:adaptive-sep}) while gating early commits by their self-fill reliability $\alpha_j^\star = \max(0, 1-2\rho_j)$ (\Prop{prop:selffill-phase}).
Before designing a decoder, we probe which internal signal inside a pretrained diffusion transformer actually predicts when waiting helps rather than harms.

\subsection{Counterfactual Diagnosis: The Raw-KL vs.\ Brier Inversion}
\label{sec:stage-a}

Across mid-decoding states sampled from math and coding trajectories on \texttt{Dream-7B} and \texttt{LLaDA-8B} (exact probe protocol in \App{app:protocols}), we hold the unmasking quota fixed and compare candidate split policies $(A, R)$ by revealing $A$ and scoring waiting slots $R$ against a sequential teacher on raw KL shift, Brier gain, and net teacher-agreement fixes.
At a late internal layer $L$, we extract readout-aligned attention weights $A_{hij}$ (preserving \texttt{Dream}'s one-token readout shift without altering FlashAttention/SDPA \citep{vaswani2017attention,dao2022flashattention}), value vectors $v_{hj}$, and head outputs $o_{hi}$ to define pairwise and sub-additive group value-sensitive influences \citep{kobayashi2020attention,elhage2021framework,mohebbi2023quantifying,xiao2024streamingllm}\preprintonly{, aligning with recent analyses of attention compressibility, value-channel geometry, layerwise key--value read depth, and representational superposition \citep{deng2023unmasking,deng2024sparse,yang2026beyondsparse,li2027valuechannels,li2027readdepth,shi2026superposition,li2026birkhoff}}:
\begin{equation*}
\begin{aligned}
D_{\mathrm{pair}}(i,j) &= \tfrac{1}{H}\textstyle\sum_{h=1}^H A_{hij}^2 \|v_{hj}{-}o_{hi}\|_2^2, \\
D_i(A) &= \tfrac{1}{H}\textstyle\sum_{h=1}^H \bigl\|\textstyle\sum_{j \in A} A_{hij}(v_{hj}{-}o_{hi})\bigr\|_2^2.
\end{aligned}
\end{equation*}
Inside our decoder, normalizing by query output energy yields the dimensionless relative perturbation norm $\widetilde{D}_i(A) = \sqrt{D_i(A) / (\tfrac{1}{H}\sum_h \|o_{hi}\|_2^2 + \epsilon)}$, computed across all block positions on GPU via exact Gram contractions (\App{app:protocols}).

\Fig{fig:stage-a} reveals three consistent empirical laws across both architectures:
\begin{enumerate}[label=(\roman*),nosep,leftmargin=*]
  \item \emph{The raw-KL vs.\ Brier inversion:} Maximizing raw KL without reliability gating systematically backfires on both models (\Fig{fig:stage-a}a). Every ungated coupling signal correlates strongly positively with raw waiting-slot KL yet correlates strictly \emph{negatively} with Brier gain (and near zero with net teacher fixes), confirming \Prop{prop:selffill-phase}: coupling must pair with commit-reliability gating.
  \item \emph{Value-sensitive influence in late internal layers:} Among coupling-driven splits, value-sensitive reservation at a late internal layer ($L = n_{\mathrm{layers}} - 4$) improves Brier gain and net teacher fixes over one-dimensional distance, reverse-DUS, and final-layer attention on both backbones, with weaker Brier harm than raw attention at the same depth.
  \item \emph{Negative three-way interaction residuals:} Mean three-way KL residuals $\Delta_{i;jk} = F_i(\{j,k\}) - F_i(\{j\}) - F_i(\{k\})$ are negative on both backbones, motivating the sub-additive group norm $\widetilde{D}_i(A) \le \sum_{j\in A}\widetilde{D}_{\mathrm{pair}}(i,j)$ (\App{app:cond-proofs}).
\end{enumerate}

\subsection{\methodres{}: Last-Touch Value-Influence Reservation}
\label{sec:arc-reserve}

Turning these findings into a drop-in training-free decoder, \textbf{\methodres{}} operates inside standard compacted block KV caching ($B{=}32$, shared across all compared decoders).
At active block step $t$ with masked set $M_t$, top predictions $\hat{y}_i$, negative log-confidences $\ell_i = -\log p_{\max}(i)$, entropies $H_i$, and self-fill error rates $\rho_i = 1 - p_{\max}(i)$, \methodres{} captures layer $L = n_{\mathrm{layers}}-4$ during the normal forward pass and weights each committed token $j$ by its reliability factor $\alpha_j^\star = \max(0, 1 - 2\rho_j)$.

\paragraph{Asymmetric last-touch reservation.}
ADAS \citep{sahin2026adas} discounts candidate confidence by final-layer attention weighted by source uncertainty, $c_i - \alpha\sum_{j \in A_t} A_{ij}(1{-}c_j)$, which vanishes whenever committed token $j$ is already confident ($c_j \to 1$) while holding the base stopping count fixed.
\methodres{} reverses this weighting to match last-touch geometry: once reliable tokens $A_t$ are selected, each remaining candidate $i$'s admission score is discounted by its reliability-weighted relative perturbation norm from $A_t$:
\begin{equation}
\mathrm{score}(i \mid A_t) = \log p_{\max}(i) - \beta_{\mathrm{lt}}\,\widetilde{D}_i(A_t;\, \alpha^\star).
\label{eq:lt-score}
\end{equation}
We instantiate two clean variants of $\widetilde{D}_i(A_t;\,\alpha^\star)$: \textbf{\methodres{}-Group} evaluates the exact sub-additive group norm on $w_j = \alpha_j^\star \ones[j \in A_t]$, whereas \textbf{\methodres{}-Pair} uses its pairwise upper bound $\sum_{j \in A_t} \alpha_j^\star \widetilde{D}_{\mathrm{pair}}(i,j)$.
Independent confident tokens ($\widetilde{D}_i \approx 0$) commit immediately; uncertain tokens strongly driven by newly revealed reliable context wait one pass before committing.

\paragraph{Unified operating spectrum.}
\Alg{alg:arc-reserve} spans the full quality--latency curve through one mechanism (exact constants in \App{app:protocols}):
\begin{itemize}[leftmargin=*,nosep,itemsep=0.2ex]
  \item \textbf{High-accuracy regime ($\tau$):} Greedily admit masked slots satisfying $\mathrm{score}(i \mid A_t) \ge \log\tau$ (always admitting top-1). Setting $\beta_{\mathrm{lt}}{=}0$ recovers Fast-dLLM; positive $\beta_{\mathrm{lt}}$ lets independent tokens commit at a looser threshold (saving forward passes and wall time) while reserving strongly coupled tokens.
  \item \textbf{Fixed-budget fast and mid regimes ($T_{\blk}$):} When remaining steps $d = T_{\blk}{-}1{-}t$ constrain span closure ($2^d{-}1 < B$), a horizon dynamic program places non-adjacent anchors $\calA_t$ prioritizing confident, high-outgoing-influence source tokens, followed by greedy expansion via~\eqref{eq:lt-score} under a fast confidence--entropy guard (\App{app:protocols}).
\end{itemize}

\begin{algorithm}[t]
\caption{\methodres{} — Active Block Step $t$}
\label{alg:arc-reserve}
\begin{algorithmic}[1]
\REQUIRE Logits $z$, mask $M_t$, layer-$L$ state $\calK$, threshold $\tau$, penalty $\beta_{\mathrm{lt}}$, optional step cap $T_{\blk}$.
\STATE \textbf{if} $T_{\blk}$ set \textbf{and} $t{=}T_{\blk}{-}1$ \textbf{then return} unmask all $M_t$ ($\arg\max z$)
\STATE Compute $p_{\max}, \ell, H$, trust $\alpha_j^\star = \max(0, 1{-}2\rho_j)$, $\widetilde{D}$, and outgoing bonus $b_i$ ($\eta_b{=}0$ if $T_{\blk}$ unset, else $0.15$).
\STATE Init $A_t$: horizon DP anchors $\calA_t$ if $T_{\blk}$ active, else $\{\arg\max_{i \in M_t} p_{\max,i}\}$.
\WHILE{$\exists\, i \in M_t \setminus A_t$ passing~\eqref{eq:lt-score} ($\ge \log\tau$ or fast guard)}
  \STATE $i^\star \gets \arg\max_{\text{elig. } i} \bigl(\mathrm{score}(i \mid A_t) + \eta_b b_i\bigr)$; \ $A_t \gets A_t \cup \{i^\star\}$.
\ENDWHILE
\RETURN unmask $A_t$ with $\hat{y}_{A_t}$
\end{algorithmic}
\vspace{-4pt}
\end{algorithm}

\section{Experiments}
\label{sec:experiments}

\paragraph{Experimental setup.}
We evaluate \methodres{} on \texttt{Dream-v0-Instruct-7B} \citep{ye2025dream} and \texttt{LLaDA-8B-Instruct} \citep{nie2025llada} across four full test suites ($4{,}966$ items): GSM8K \citep{cobbe2021gsm8k}, MATH-500 \citep{hendrycks2021math,lightman2024lets}, HumanEval \citep{chen2021humaneval}, and MBPP \citep{austin2021mbpp}.
All compared decoders run strictly interleaved inside one shared compacted block KV-cache engine on one homogeneous GPU per benchmark, reporting end-to-end amortized wall-clock latency alongside exact pre-stop scoring and sandboxed code execution (\App{app:protocols}).
We compare against ten training-free baseline families under their published defaults: Native Top-$K$, DUS \citep{luxembourg2026plan}, ADAS \citep{sahin2026adas} in fast and high-accuracy modes, ReMDM \citep{wang2025remdm}, EB-Sampler \citep{benhamu2025eb}, CB+Spacing and EB+Spacing \citep{luxembourg2026plan}, DAPD \citep{kim2026dapd}, Fast-dLLM \citep{wu2025fastdllm}, and a matched-budget shuffled-influence control preserving the active edge multiset.

\begin{figure}[t]
  \centering
  \includegraphics[width=\figonecolwidth]{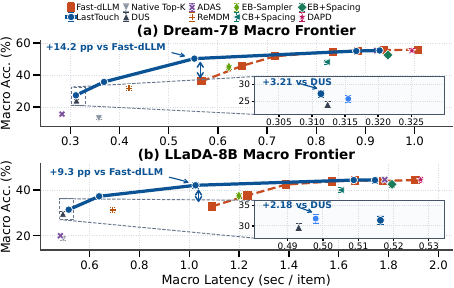}
  \vspace{-6pt}
  \caption{\textbf{Dual-backbone macro quality--latency frontiers (mean $\pm 1$ SE).}
  \methodres{} traces a unified curve across fixed-budget and threshold regimes, opening a wide mid-budget margin over Fast-dLLM ($\tau{\in}[0.50, 0.70]$), EB-Sampler, and CB+Spacing while matching near-ceiling baselines faster; insets magnify ultra-fast separation over DUS.}
  \label{fig:macro-frontier}
  \vspace{-6pt}
\end{figure}

\begin{table*}[t]
\centering
\scriptsize
\setlength{\tabcolsep}{1.6pt}
\setlength{\aboverulesep}{1.1pt}
\setlength{\belowrulesep}{1.1pt}
\renewcommand{\arraystretch}{0.69}
\resizebox{\textwidth}{!}{%
\begin{tabular}{@{}l|cc|cc|cc|cc||ccc@{}}
\toprule
\multirow{2}{*}{\textbf{Method (compacted cache)}} & \multicolumn{2}{c|}{\textbf{GSM8K} (1,319)} & \multicolumn{2}{c|}{\textbf{MATH-500} (500)} & \multicolumn{2}{c|}{\textbf{HumanEval} (164)} & \multicolumn{2}{c||}{\textbf{MBPP} (500)} & \multicolumn{3}{c}{\textbf{Overall Avg}} \\
& Acc\% $\pm$ SE & s/q & Acc\% $\pm$ SE & s/q & Pass@1 $\pm$ SE & s/q & Pass@1 $\pm$ SE & s/q & Acc\% $\pm$ SE & s/q & Spd. \\
\midrule
\multicolumn{12}{@{}l@{}}{\textbf{\texttt{Dream-v0-Instruct-7B}} (homogeneous GPU per task: \texttt{A100} GSM8K; \texttt{L40} MATH/HE/MBPP)} \\
\midrule
\multicolumn{12}{@{}l@{}}{\emph{Ultra-Fast ($T{=}5$)}} \\
Native Top-$K$ ($T{=}5$) & 20.77\pmerr{1.12} & 0.21 & 5.40\pmerr{1.01} & 0.50 & 9.15\pmerr{2.25} & 0.41 & 16.00\pmerr{1.64} & 0.31 & 12.83\pmerr{0.79} & 0.36 & 2.81$\times$ \\
ADAS (Fast) & 30.63\pmerr{1.27} & 0.17 & 5.60\pmerr{1.03} & 0.37 & 6.10\pmerr{1.87} & 0.31 & 19.80\pmerr{1.78} & 0.28 & 15.53\pmerr{0.76} & 0.28 & 3.56$\times$ \\
DUS & 40.71\pmerr{1.35} & 0.18 & 15.20\pmerr{1.61} & 0.46 & 17.68\pmerr{2.98} & 0.30 & 22.80\pmerr{1.88} & 0.31 & 24.10\pmerr{1.02} & 0.31 & 3.22$\times$ \\
\rowcolor{oursbg} \methodres{}-Adapt ($T{=}5$) & \textbf{45.94\pmerr{1.37}} & 0.19 & \textbf{19.00\pmerr{1.75}} & 0.46 & \textbf{18.29\pmerr{3.02}} & 0.30 & \textbf{26.00\pmerr{1.96}} & 0.30 & \textbf{27.31\pmerr{1.06}} & 0.31 & 3.23$\times$ \\
\rowcolor{oursbg} \methodres{}-Pair ($T{=}5$) & 45.11\pmerr{1.37} & 0.19 & 18.00\pmerr{1.72} & 0.46 & 16.46\pmerr{2.90} & 0.30 & 23.60\pmerr{1.90} & 0.31 & 25.79\pmerr{1.03} & 0.32 & 3.19$\times$ \\
\cmidrule{1-12}
\multicolumn{12}{@{}l@{}}{\emph{Mid-Budget}} \\
ReMDM ($T{=}8$) & 48.60\pmerr{1.38} & 0.25 & 20.40\pmerr{1.80} & 0.59 & 26.22\pmerr{3.43} & 0.46 & 32.20\pmerr{2.09} & 0.38 & 31.85\pmerr{1.15} & 0.42 & 2.40$\times$ \\
Fast-dLLM ($\tau{=}0.50$) & 55.12\pmerr{1.37} & 0.39 & 29.00\pmerr{2.03} & 1.02 & 27.44\pmerr{3.48} & 0.45 & 32.80\pmerr{2.10} & 0.41 & 36.09\pmerr{1.19} & 0.57 & 1.78$\times$ \\
EB-Sampler & 63.76\pmerr{1.32} & 0.44 & 31.00\pmerr{2.07} & 1.05 & 46.95\pmerr{3.90} & 0.54 & 38.40\pmerr{2.18} & 0.47 & 45.03\pmerr{1.27} & 0.62 & 1.62$\times$ \\
Fast-dLLM ($\tau{=}0.60$) & 65.13\pmerr{1.31} & 0.46 & 35.00\pmerr{2.13} & 1.17 & 39.02\pmerr{3.81} & 0.50 & 43.80\pmerr{2.22} & 0.46 & 45.74\pmerr{1.27} & 0.65 & 1.55$\times$ \\
CB+Spacing & 63.00\pmerr{1.33} & 0.59 & \textbf{37.00\pmerr{2.16}} & 1.41 & 47.56\pmerr{3.90} & 0.71 & 45.20\pmerr{2.23} & 0.58 & 48.19\pmerr{1.29} & 0.82 & 1.23$\times$ \\
\rowcolor{oursbg} \methodres{}-Group ($T{=}7$) & 50.87\pmerr{1.38} & 0.24 & 25.80\pmerr{1.96} & 0.55 & 32.93\pmerr{3.67} & 0.34 & 33.20\pmerr{2.11} & 0.35 & 35.70\pmerr{1.22} & 0.37 & 2.73$\times$ \\
\rowcolor{oursbg} \methodres{}-Group ($T{=}13$) & \textbf{65.28\pmerr{1.31}} & 0.38 & 35.40\pmerr{2.14} & 0.85 & \textbf{53.66\pmerr{3.89}} & 0.50 & \textbf{46.80\pmerr{2.23}} & 0.48 & \textbf{50.28\pmerr{1.29}} & 0.55 & 1.82$\times$ \\
\cmidrule{1-12}
\multicolumn{12}{@{}l@{}}{\emph{Near-Ceiling}} \\
EB+Spacing & 68.54\pmerr{1.28} & 0.66 & 37.80\pmerr{2.17} & 1.59 & 54.88\pmerr{3.89} & 0.81 & 48.80\pmerr{2.24} & 0.72 & 52.50\pmerr{1.29} & 0.95 & 1.06$\times$ \\
DAPD & 71.49\pmerr{1.24} & 0.74 & 41.20\pmerr{2.20} & 1.67 & 55.49\pmerr{3.88} & 0.85 & \textbf{52.80\pmerr{2.23}} & 0.72 & 55.25\pmerr{1.29} & 0.99 & 1.01$\times$ \\
Fast-dLLM ($\tau{=}0.90$) & 71.42\pmerr{1.24} & 0.69 & 41.40\pmerr{2.20} & 1.63 & \textbf{57.32\pmerr{3.86}} & 0.75 & 52.40\pmerr{2.23} & 0.69 & 55.63\pmerr{1.28} & 0.94 & 1.07$\times$ \\
Fast-dLLM ($\tau{=}0.95$) & 71.72\pmerr{1.24} & 0.73 & \textbf{41.80\pmerr{2.21}} & 1.72 & \textbf{57.32\pmerr{3.86}} & 0.83 & 52.60\pmerr{2.23} & 0.75 & \textbf{55.86\pmerr{1.28}} & 1.01 & 1.00$\times$ \\
ADAS ($\tau{=}0.90$) & 70.74\pmerr{1.25} & 0.71 & 41.20\pmerr{2.20} & 1.59 & \textbf{57.32\pmerr{3.86}} & 0.71 & 52.00\pmerr{2.23} & 0.68 & 55.31\pmerr{1.28} & 0.92 & 1.09$\times$ \\
\rowcolor{oursbg} \methodres{}-Pair ($\tau{=}0.76$) & 71.27\pmerr{1.25} & 0.65 & \textbf{41.80\pmerr{2.21}} & 1.54 & 54.27\pmerr{3.89} & 0.70 & \textbf{52.80\pmerr{2.23}} & 0.63 & 55.03\pmerr{1.29} & 0.88 & 1.14$\times$ \\
\rowcolor{oursbg} \methodres{}-Pair ($\tau{=}0.84$) & \textbf{71.80\pmerr{1.24}} & 0.68 & 41.40\pmerr{2.20} & 1.61 & 55.49\pmerr{3.88} & 0.75 & \textbf{52.80\pmerr{2.23}} & 0.68 & 55.37\pmerr{1.29} & 0.93 & 1.08$\times$ \\
\midrule
\multicolumn{12}{@{}l@{}}{\textbf{\texttt{LLaDA-8B-Instruct}} (homogeneous GPU per task: \texttt{A100} GSM8K; \texttt{L40} MATH/HE/MBPP)} \\
\midrule
\multicolumn{12}{@{}l@{}}{\emph{Ultra-Fast ($T{=}5$)}} \\
Native Top-$K$ ($T{=}5$) & 38.13\pmerr{1.34} & 0.38 & 18.00\pmerr{1.72} & 0.71 & 7.32\pmerr{2.03} & 0.44 & 10.60\pmerr{1.38} & 0.44 & 18.51\pmerr{0.82} & 0.49 & 3.86$\times$ \\
ADAS (Fast) & 40.94\pmerr{1.35} & 0.36 & 17.40\pmerr{1.70} & 0.72 & 11.59\pmerr{2.50} & 0.45 & 9.60\pmerr{1.32} & 0.41 & 19.88\pmerr{0.89} & 0.48 & 3.95$\times$ \\
DUS & 63.68\pmerr{1.32} & 0.38 & 24.60\pmerr{1.93} & 0.71 & 16.46\pmerr{2.90} & 0.45 & 13.60\pmerr{1.53} & 0.43 & 29.59\pmerr{1.01} & 0.49 & 3.87$\times$ \\
\rowcolor{oursbg} \methodres{}-Adapt ($T{=}5$) & \textbf{66.11\pmerr{1.30}} & 0.42 & 25.00\pmerr{1.94} & 0.75 & \textbf{20.12\pmerr{3.13}} & 0.47 & 14.20\pmerr{1.56} & 0.43 & 31.36\pmerr{1.05} & 0.52 & 3.70$\times$ \\
\rowcolor{oursbg} \methodres{}-Pair ($T{=}5$) & 64.97\pmerr{1.31} & 0.39 & \textbf{27.40\pmerr{1.99}} & 0.72 & 19.51\pmerr{3.09} & 0.45 & \textbf{15.20\pmerr{1.61}} & 0.43 & \textbf{31.77\pmerr{1.06}} & 0.50 & 3.83$\times$ \\
\cmidrule{1-12}
\multicolumn{12}{@{}l@{}}{\emph{Mid-Budget}} \\
ReMDM ($T{=}8$) & 62.55\pmerr{1.33} & 0.53 & 25.80\pmerr{1.96} & 1.00 & 16.46\pmerr{2.90} & 0.64 & 20.60\pmerr{1.81} & 0.61 & 31.35\pmerr{1.04} & 0.69 & 2.76$\times$ \\
Fast-dLLM ($\tau{=}0.50$) & 65.96\pmerr{1.30} & 0.88 & 25.20\pmerr{1.94} & 1.61 & 17.68\pmerr{2.98} & 0.79 & 22.40\pmerr{1.86} & 1.08 & 32.81\pmerr{1.06} & 1.09 & 1.75$\times$ \\
EB-Sampler & 74.15\pmerr{1.21} & 0.92 & 30.60\pmerr{2.06} & 1.69 & 21.34\pmerr{3.20} & 1.10 & 23.80\pmerr{1.90} & 1.09 & 37.47\pmerr{1.11} & 1.20 & 1.59$\times$ \\
Fast-dLLM ($\tau{=}0.60$) & 72.48\pmerr{1.23} & 1.01 & 31.00\pmerr{2.07} & 1.87 & 19.51\pmerr{3.09} & 0.90 & 27.40\pmerr{1.99} & 1.15 & 37.60\pmerr{1.10} & 1.23 & 1.55$\times$ \\
CB+Spacing & 72.55\pmerr{1.23} & 1.30 & 31.20\pmerr{2.07} & 2.35 & 27.44\pmerr{3.48} & 1.25 & 28.80\pmerr{2.03} & 1.52 & 40.00\pmerr{1.17} & 1.61 & 1.19$\times$ \\
\rowcolor{oursbg} \methodres{}-Group ($T{=}7$) & 70.96\pmerr{1.25} & 0.50 & 30.20\pmerr{2.05} & 0.92 & 25.61\pmerr{3.41} & 0.58 & 22.20\pmerr{1.86} & 0.55 & 37.24\pmerr{1.14} & 0.64 & 2.99$\times$ \\
\rowcolor{oursbg} \methodres{}-Group ($T{=}13$) & \textbf{75.89\pmerr{1.18}} & 0.84 & \textbf{32.60\pmerr{2.10}} & 1.50 & \textbf{30.49\pmerr{3.59}} & 0.89 & \textbf{29.40\pmerr{2.04}} & 0.87 & \textbf{42.09\pmerr{1.20}} & 1.03 & 1.86$\times$ \\
\cmidrule{1-12}
\multicolumn{12}{@{}l@{}}{\emph{Near-Ceiling}} \\
EB+Spacing & 74.75\pmerr{1.20} & 1.50 & 33.40\pmerr{2.11} & 2.61 & 32.93\pmerr{3.67} & 1.57 & 29.00\pmerr{2.03} & 1.56 & 42.52\pmerr{1.21} & 1.81 & 1.05$\times$ \\
DAPD & 77.94\pmerr{1.14} & 1.61 & 34.80\pmerr{2.13} & 2.89 & 33.54\pmerr{3.69} & 1.55 & \textbf{32.00\pmerr{2.09}} & 1.66 & 44.57\pmerr{1.22} & 1.93 & 0.99$\times$ \\
Fast-dLLM ($\tau{=}0.90$) & 78.01\pmerr{1.14} & 1.49 & 34.60\pmerr{2.13} & 2.62 & 31.71\pmerr{3.63} & 1.44 & 31.80\pmerr{2.08} & 1.56 & 44.03\pmerr{1.21} & 1.78 & 1.07$\times$ \\
Fast-dLLM ($\tau{=}0.95$) & \textbf{78.24\pmerr{1.14}} & 1.61 & 34.60\pmerr{2.13} & 2.79 & 32.93\pmerr{3.67} & 1.58 & 31.80\pmerr{2.08} & 1.66 & 44.39\pmerr{1.22} & 1.91 & 1.00$\times$ \\
ADAS ($\tau{=}0.90$) & 77.94\pmerr{1.14} & 1.49 & 34.80\pmerr{2.13} & 2.66 & \textbf{34.15\pmerr{3.70}} & 1.41 & 31.40\pmerr{2.08} & 1.58 & \textbf{44.57\pmerr{1.22}} & 1.78 & 1.07$\times$ \\
\rowcolor{oursbg} \methodres{}-Pair ($\tau{=}0.76$) & 77.86\pmerr{1.14} & 1.42 & 34.60\pmerr{2.13} & 2.51 & 33.54\pmerr{3.69} & 1.26 & 31.60\pmerr{2.08} & 1.44 & 44.40\pmerr{1.22} & 1.66 & 1.15$\times$ \\
\rowcolor{oursbg} \methodres{}-Pair ($\tau{=}0.84$) & 78.17\pmerr{1.14} & 1.46 & \textbf{35.00\pmerr{2.13}} & 2.58 & 32.93\pmerr{3.67} & 1.40 & 31.40\pmerr{2.08} & 1.54 & 44.37\pmerr{1.21} & 1.75 & 1.09$\times$ \\
\bottomrule
\end{tabular}}
\vspace{-5pt}
\caption{\textbf{Full-scale quality--latency results on \texttt{Dream-7B} and \texttt{LLaDA-8B} by speed regime (mean $\pm$ 1 SE)} under the shared compacted block KV-cache engine. \textbf{Bold}: best accuracy per column within each regime; \textbf{Overall Avg}: 4-task macro average and speedup (Spd.) vs.\ Fast-dLLM ($\tau{=}0.95$); shuffled controls in \Tab{tab:app-causal-control}.}
\label{tab:main-results}
\vspace{1pt}
\end{table*}

\begin{figure*}[t]
  \centering
  \includegraphics[width=\textwidth]{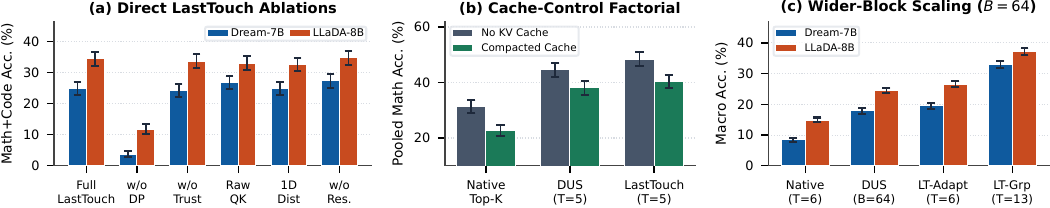}
  \vspace{-8pt}
  \caption{\textbf{Direct diagnostics on \methodres{} (mean $\pm 1$ SE).}
  \textbf{(a)}~Direct \methodres{}-Adapt ($T{=}5$) ablations across math and code confirm that horizon DP is load-bearing and reveal a tight-flush reservation trade-off.
  \textbf{(b)}~A direct $3{\times}2$ cache factorial preserves strict \methodres{} dominance with and without KV caching.
  \textbf{(c)}~Full four-benchmark $B{=}64$ scaling without retuning widens the gap over Native Top-$K$ and DUS.}
  \label{fig:diagnostics}
  \vspace{-3pt}
\end{figure*}

\paragraph{Ultra-fast and mid-budget gains.}
At matched five-round latency, \methodres{}-Adapt beats Native Top-$K$, fast ADAS, and DUS on every benchmark--backbone pair using fewer forward passes (\Tab{tab:main-results}, \Fig{fig:macro-frontier}).
It lifts macro accuracy over DUS by $+3.21$ points on \texttt{Dream-7B} (pooled McNemar $p < 10^{-6}$), while \methodres{}-Pair reaches $+2.18$ points over DUS on \texttt{LLaDA-8B} and Holm-significant gains over Native Top-$K$ across all eight pairs; fast ADAS trails DUS because uncertainty-weighted attention ignores last-touch deadlines.

In the mid-budget regime, \methodres{}-Group separates sharply from threshold and spacing baselines across both models (\Tab{tab:main-results}, \App{app:per-task-curves}).
At thirteen rounds, it beats latency-matched Fast-dLLM by $+14.19$ macro points on \texttt{Dream-7B} and $+9.28$ points on \texttt{LLaDA-8B} (pooled McNemar $p < 10^{-22}$ on both), outperforms EB-Sampler and CB+Spacing at lower latency, and matches higher-threshold Fast-dLLM on \texttt{LLaDA-8B} at $1.35\times$ faster speed.

\paragraph{High-accuracy frontier and causal control.}
Near the serial ceiling, \methodres{}-Pair advances the quality--speed frontier on both backbones: its faster operating point matches peak Fast-dLLM on \texttt{LLaDA-8B} $1.15\times$ faster and ties top MATH-500 and MBPP accuracy on \texttt{Dream-7B} while dominating EB+Spacing, whereas its tighter point reaches top GSM8K on \texttt{Dream-7B} and MATH-500 on \texttt{LLaDA-8B} at lower latency than DAPD and high-accuracy ADAS (\Tab{tab:main-results}).
Against the active-to-active shuffled control (\Tab{tab:app-causal-control}), true layer-$(n{-}4)$ routing lifts near-ceiling macro accuracy on both models and adds $+1.08$ points on \texttt{LLaDA-8B} in the ultra-fast regime, matching the saturated \texttt{Dream-7B} fast pool.

\paragraph{Direct ablations, cache invariance, and wider blocks.}
\Fig{fig:diagnostics} and \App{app:extended} isolate each mechanism directly inside \methodres{}.
Removing horizon DP collapses math--code macro accuracy by over $21$ points on both models, while reliability gating and value perturbations beat uncalibrated, raw-$QK$, and 1D-distance variants on three of four panels (\Fig{fig:diagnostics}a, \Tab{tab:app-ablations}); tight-budget ablation also exposes a flush trade-off for strong reservation (\Sec{sec:discussion}).
Our direct $3{\times}2$ factorial confirms strict \methodres{} dominance over Native Top-$K$ and DUS with and without KV caching (\Fig{fig:diagnostics}b, \Tab{tab:app-factorial}), pre-stop perplexity stays favorable on the horizon-DP core (\Tab{tab:app-ppl}), extraction depth stays stable across late layers (\Tab{tab:app-generalization}), and full four-benchmark $B{=}64$ scaling without retuning lifts macro accuracy over Native Top-$K$ by over $11$ points and sweeps DUS on all eight pairs (\Fig{fig:diagnostics}c, \Tab{tab:app-b64-full}).

\section{Discussion: Practical Design Principles}
\label{sec:discussion}

Beyond benchmarking \methodres{}, our theory, counterfactual probes, and ten-baseline study reveal concrete engineering rules for anyone designing or deploying parallel MDLM decoders (\Tab{tab:design-playbook}).

\begin{table}[t]
\centering
\small
\setlength{\tabcolsep}{6pt}
\renewcommand{\arraystretch}{1.15}
\begin{tabular}{@{} >{\raggedright\arraybackslash}p{0.16\textwidth} >{\raggedright\arraybackslash}p{0.37\textwidth} >{\raggedright\arraybackslash}p{0.40\textwidth} @{}}
\toprule
\textbf{Design Axis} & \textbf{Observed Failure Mode} & \textbf{Empirical Prescription} \\
\midrule
\textbf{Regime Choice} & Conflict graphs add latency near ceiling; thresholds fail at high speed. & Use thresholds near ceiling; pair horizon DP + last-touch reservation at $1.5$--$3.5\times$ or $B \ge 64$. \\
\addlinespace[1.2pt]
\textbf{Coupling Sign} & Raw-KL ranking hurts Brier calibration; uncertainty weights vanish on strong donors. & Weight committed sources by $\alpha_j^\star = \max(0, 1{-}2\rho_j)$ so trusted commits defer coupled slots. \\
\addlinespace[1.2pt]
\textbf{Signal \& Depth} & Static 1D grids block safe commits; final-layer attention hits sinks. & Read value shifts $A_{hij}(v_{hj}{-}o_{hi})$ at layer $L \approx n{-}4$ via sub-additive group norms. \\
\addlinespace[1.2pt]
\textbf{Step Budget} & Stale logits raise KL; heavy reservation crowds tight final flushes. & Keep exact latest posteriors (\Thm{thm:temporal}); scale $\beta_{\mathrm{lt}}$ with step slack and avoid budget under-spend. \\
\bottomrule
\end{tabular}
\vspace{-4pt}
\caption{\textbf{Actionable empirical design playbook} synthesized from our theory (\Sec{sec:spatial}--\ref{sec:temporal}), counterfactual probes (\Sec{sec:stage-a}), and full evaluation (\Sec{sec:experiments}).}
\label{tab:design-playbook}
\vspace{-5pt}
\end{table}

\paragraph{Takeaway 1: Match decoder complexity to the operating speedup regime.}
\Tab{tab:main-results} and \Fig{fig:macro-frontier} expose a sharp split between near-ceiling decoding and aggressive acceleration.
At high confidence thresholds, surviving tokens are already nearly independent: simple thresholding saturates accuracy, whereas conflict graphs (DAPD) or spacing filters (EB+Spacing) add latency without lifting the ceiling.
Structural scheduling pays off at real speedups ($1.5\times$--$3.5\times$ over peak Fast-dLLM), where pure thresholds commit coupled spans together; horizon anchoring plus last-touch reservation yields large paired gains over mid-budget Fast-dLLM, ReMDM, EB-Sampler, and DUS while running much faster than CB+Spacing.

\paragraph{Takeaway 2: Gate every dependency signal by donor reliability, not uncertainty.}
Counterfactual probing (\Fig{fig:stage-a}) shows that maximizing raw predictive KL shift selects uncertain early commits that worsen waiting-slot Brier calibration across both models.
Uncertainty-weighted attention penalties such as ADAS suffer the opposite flaw: discounting by $(1{-}c_j)$ disables reservation precisely when a committed donor is confident and informative, dropping fast ADAS below DUS (\Tab{tab:main-results}).
Coupling estimators should therefore multiply by calibrated reliability $\alpha_j^\star = \max(0, 1{-}2\rho_j)$\preprintonly{, echoing finite-sample calibration and evaluation-stability principles established for large language models \citep{li2026recalibrating,long2027coresets}}.

\paragraph{Takeaway 3: Prefer horizon DP plus late-layer value perturbations, scaled to step slack.}
Direct \methodres{} ablations (\Fig{fig:diagnostics}a, \Tab{tab:app-ablations}) rank component impact clearly: horizon DP prevents collapse, while late-layer value perturbations $A_{hij}(v_{hj}{-}o_{hi})$ at $L \approx n{-}4$ beat raw $QK$ attention and static 1D distance across most panels by filtering low-value sinks \citep{xiao2024streamingllm} and staying flat across late layers (\Tab{tab:app-generalization})\preprintonly{, consistent with recent findings on attention compressibility, value-channel geometry, layerwise key--value read depth, kernel limitations of raw attention, and feature superposition \citep{yang2026beyondsparse,li2027valuechannels,li2027readdepth,ke2025curse,shi2026superposition}}.
Ablating $\beta_{\mathrm{lt}}{=}0$ under tight five-round budgets shows that heavy reservation can crowd the final forced flush; practitioners should scale reservation weight with step slack, using lighter deferral under tight fixed caps and stronger deferral when deferred slots receive dedicated passes.

\paragraph{Takeaway 4: Invest engineering budget in step allocation and wider blocks.}
Because \Thm{thm:temporal}(i) rules out naive logit extrapolation for an exact oracle, training-free decoders should keep exact latest posteriors and optimize \emph{where} passes are spent.
Tightening early admission eliminates five-round under-spend and sweeps DUS on all eight pairs (\Tab{tab:main-results}), whereas cross-block banking adds little when most blocks use all rounds (\Tab{tab:app-ablations}).
Scaling to $B{=}64$ without retuning collapses Native Top-$K$ while \methodres{}-Adapt sweeps DUS on every pair and \methodres{}-Group runs over twice as fast as CB+Spacing and mid-threshold Fast-dLLM (\Fig{fig:diagnostics}c, \Tab{tab:app-b64-full}), confirming \Thm{thm:adaptive-sep} as blocks widen\preprintonly{ and connecting parallel inference budgets to broader spectral resource laws, non-canonical reasoning jumps, mathematical generation limits, and parameter-efficient or reward-driven post-training \citep{yang2026spectrum,yang2026pretraining,shi2026jump,li2026flood,li2026peft}}.

\vspace{-3pt}
\section{Related Work}
\label{sec:related}

\paragraph{Masked diffusion language models.}
Early non-autoregressive decoders accelerated generation via iterative masking \citep{gu2018nat,ghazvininejad2019maskpredict,gu2019levenshtein,qian2021glancing,chang2022maskgit}, followed by discrete and continuous diffusion formulations \citep{austin2021d3pm,hoogeboom2021argmax,campbell2022ctmc,li2022diffusionlm,han2023ssdlm}.
Modern absorbing masked designs, including SEDD \citep{lou2024discrete}, MDLM \citep{sahoo2024simple}, MD4 \citep{shi2024md4}, reparameterized diffusion \citep{zheng2024reparameterized}, Discrete Flow Matching \citep{gat2024dfm}, RADD \citep{ou2025radd}, and Block Diffusion \citep{arriola2025block}, scaled alongside DiffuLLaMA \citep{gong2025diffullama} to billion-parameter backbones such as \texttt{LLaDA} \citep{nie2025llada}, \texttt{Dream} \citep{ye2025dream}, \texttt{Seed Diffusion} \citep{song2025seed}, and \texttt{Mercury} \citep{khanna2025mercury}\preprintonly{, complemented by theoretical analyses of shortcut diffusion and flow-based generative models \citep{chen2025homo,cao2025videoflow,long2025flowts}}.

\paragraph{Parallel decoding acceleration and caching.}
Uncertainty samplers such as Fast-dLLM \citep{wu2025fastdllm,wu2026fastdllmv2}, EB-Sampler \citep{benhamu2025eb}, SlowFast \citep{wei2026slowfast}, Prophet \citep{li2026prophet}, and layerwise reliability rules \citep{he2026reliable} adapt batch sizes via confidence or entropy budgets, while CreditDecoding \citep{wang2026creditdecoding} and WINO \citep{hong2026wino} bank credit or revoke drafts (alongside autoregressive speculative decoding \citep{leviathan2023speculative,cai2024medusa,fu2024lookahead}).
Dependency-aware schedulers add spacing or interaction penalties: DUS and CB+Spacing \citep{luxembourg2026plan} use dilated 1D grids, DAPD \citep{kim2026dapd} and CLAD \citep{qi2026clad} filter attention-graph conflicts, ADAS \citep{sahin2026adas} discounts confidence by uncertainty-weighted final-layer attention under fixed counts, and recent methods probe pairwise coupling, effective resistance, learned inconsistency, or spatial horizons \citep{zoabi2026meanfield,mendelman2026grid,oved2026measured,fruytier2026pig,huang2026shore}.
Orthogonal caching and remasking reuse states or revisit uncertain sites \citep{zhang2023h2o,ma2025dkvcache,liu2025dllmcache,wang2025remdm,song2026sparsedllm}\preprintonly{, alongside studies of attention compressibility, KV-cache quantization and cross-layer sharing, sublinear streaming and RoPE circuit complexity, long-context compression, low-bit scaling, and looped multi-step transformers \citep{yang2026beyondsparse,li2027valuechannels,li2027readdepth,xiong2025parallelcomp,deng2024sparse,addanki2023streaming,li2024ioattention,chen2024ropecircuit,liang2025prefix,daliri2025onebit,chen2024looped}}.
Unlike uncertainty-weighted attention penalties that vanish on confident sources, \methodres{} gates value perturbations by reliability $\alpha_j^\star$ to reserve coupled slots behind reliable early commits.

\paragraph{Sampling theory and calibration.}
Prior theory analyzes parallel speedups \citep{li2025breaking,feng2025theoretical}, adaptive complexity \citep{dmitriev2026efficient}, discrete round sizes and continuous-time error \citep{lavenant2025error,chen2026optimal}, and generation order \citep{shih2022anyorder,zhang2026generation}, while calibration studies document confidence gaps in neural generators \citep{guo2017calibration,kadavath2022know,tian2023calibration}\preprintonly{, alongside work on minimax recalibration, evaluation coreset stability, hypergraph identifiability, spectral resource and scaling laws, representational geometry, and mathematical or non-canonical reasoning \citep{li2026recalibrating,long2027coresets,li2027hypergraph,yang2026spectrum,yang2025scaling,cao2025bandlimited,shi2026superposition,li2026birkhoff,yang2026pretraining,shi2026jump,li2026flood,li2026peft}}.
We unify higher-order Efron--Stein hypergraph structure \citep{efron1981jackknife,odonnell2021analysis,cheilaris2012unique} with fixed-order temporal coarsening via an exact coalescing bridge (\Thm{thm:temporal}), separate Monge convexity \citep{yao1980efficient,burkard1996monge} from global non-convexity, and prove an adaptive separation (\Thm{thm:adaptive-sep}) alongside a self-fill Brier threshold (\Prop{prop:selffill-phase}); see \App{app:related} for an extended survey.

\vspace{-6pt}
\section{Conclusion}
\label{sec:conclusion}

Parallel decoding in masked diffusion language models hinges on one asymmetric question: \emph{which uncertain tokens should wait for which reliable early commits?}
Through the Efron--Stein spectrum, we proved that parallel distortion equals to second order the energy of final-round ties, linked temporal coarsening directly to newly created spatial ties, separated adaptive reservation from every static schedule by a linear round gap, and derived the Brier threshold separating helpful early commits from error propagation.
Counterfactual probing on \texttt{Dream-7B} and \texttt{LLaDA-8B} confirmed this raw-KL versus Brier inversion, motivating \textbf{\methodres{}} to pair reliability gating with value-sensitive last-touch reservation.
Across math and code benchmarks, \methodres{} advances the quality--latency frontier without retraining, pointing toward adaptive remasking and dependency-aware diffusion training.

\section*{Limitations}
Our work has two primary scope boundaries.
First, the fixed-schedule last-touch law (\Thm{thm:spatial}) and temporal coalescing bridge (\Thm{thm:temporal}(ii)) are second-order weak-coupling results; while our adaptive separation (\Thm{thm:adaptive-sep}), holding optimality (\Thm{thm:temporal}(i)), Monge convexity (\Thm{thm:temporal}(iii)), and self-fill threshold (\Prop{prop:selffill-phase}) are non-perturbative, higher-order interactions can emerge under strong coupling.
Second, while our experiments validate two distinct dense diffusion architectures across late layer depths ($L \in [n{-}8, n{-}1]$) and block widths ($B \in \{32, 64\}$) up to $512$ generated tokens, mixture-of-experts diffusion models and multi-thousand-token reasoning trajectories remain open directions for future scaling.

\bibliographystyle{plainnat}
\bibliography{refs}

\clearpage
\appendix
\startcontents[appendix]
\begin{center}
  {\Large\bfseries APPENDIX}
\end{center}
\vspace{0.3em}
\printcontents[appendix]{l}{1}{\section*{Contents}\setcounter{tocdepth}{2}}
\vspace{0.6em}
\paragraph{Reader roadmap.}
\App{app:related} surveys the broader literature across discrete diffusion models, parallel and speculative decoding, graphical information theory, calibration, and attention readout geometry.
\App{app:proofs}--\ref{app:cond-proofs} provide full formal statements and complete proofs of \Thm{thm:spatial}, \Thm{thm:adaptive-sep}, \Thm{thm:temporal}, and \Prop{prop:selffill-phase}, together with the deferred feasibility and continuum horizon analysis.
\App{app:protocols} specifies backbone alignment, exact hyperparameters, benchmark evaluation rules, and official baseline configurations.
\App{app:extended} reports per-benchmark operating curves, component ablations, the cache-control factorial, strictly-causal pre-stop perplexity, depth and wider-block generalization, and active-to-active shuffled-influence controls.

\vspace{0.6em}
\clearpage
\section{Extended Related Work}
\label{app:related}

This appendix expands the discussion in \Sec{sec:related} across four research lineages that frame the theoretical, algorithmic, and empirical scope of \methodres{}.

\subsection{Discrete and Masked Diffusion Language Models}
\label{app:rel-mdlm}

Order-agnostic sequence modeling predates modern diffusion transformers through neural autoregressive distribution estimators \citep{uria2014deep}, permutation language modeling \citep{yang2019xlnet}, and any-order autoregressive generation \citep{hoogeboom2022ardm,shih2022anyorder}.
Early discrete diffusion frameworks formulated corruption over categorical state spaces via multinomial and absorbing kernels \citep{austin2021d3pm,hoogeboom2021argmax} and continuous-time Markov chains \citep{campbell2022ctmc}.
Parallel lines investigated continuous embedding denoising \citep{li2022diffusionlm}, sequence-to-sequence text diffusion \citep{gong2023diffuseq}, analog bit relaxation \citep{chen2023analogbits}, and simplex-based semi-autoregressive blocks \citep{han2023ssdlm}.

Recent absorbing-state masked diffusion models dramatically simplified training and likelihood estimation by tying score ratios and reparameterized reverse transitions directly to masked-token prediction \citep{lou2024discrete,sahoo2024simple,shi2024md4,zheng2024reparameterized,ou2025radd}, complemented by discrete flow matching \citep{gat2024dfm}, block-wise semi-autoregressive diffusion \citep{arriola2025block}, and variable-length edit flows \citep{havasi2025editflows}.
Scaling laws and autoregressive-to-diffusion adaptation brought masked diffusion models to billion-parameter reasoning and code generation in \texttt{DiffuLLaMA} \citep{gong2025diffullama}, \texttt{LLaDA} \citep{nie2025llada,nie2025scaling}, \texttt{Dream} \citep{ye2025dream}, \texttt{Seed Diffusion} \citep{song2025seed}, and \texttt{Mercury} \citep{khanna2025mercury}.
Because our spatial--temporal theory operates over fixed-canvas conditional factorization, variable-length insertion/deletion processes \citep{havasi2025editflows} represent an orthogonal extension beyond our fixed-grid scope.\preprintonly{ Related theoretical studies analyze step compression in shortcut diffusion \citep{chen2025homo}, latent polynomial flow matching \citep{cao2025videoflow}, and flow-based temporal sequence generation \citep{long2025flowts}.}

\subsection{Parallel and Speculative Decoding Acceleration}
\label{app:rel-accel}

Accelerating sequence generation without sacrificing joint coherence has been pursued across both autoregressive and non-autoregressive architectures.
In non-autoregressive translation and vision, iterative mask-predict \citep{gu2018nat,ghazvininejad2019maskpredict,chang2022maskgit}, Levenshtein editing \citep{gu2019levenshtein}, and glancing training \citep{qian2021glancing} exposed the tension between parallel step counts and multimodal token collisions.
In autoregressive language models, blockwise verification \citep{stern2018blockwise}, exact speculative decoding \citep{leviathan2023speculative,chen2023speculative}, tree-structured multi-head drafting \citep{cai2024medusa}, feature-conditioned drafting \citep{li2024eagle}, and Jacobi or lookahead fixed-point decoding \citep{santilli2023jacobi,fu2024lookahead} exploit parallel verification passes to accept multiple tokens only when conditional distributions agree.

Within masked diffusion models, training-free acceleration divides into uncertainty-based, caching-based, and dependency-aware strategies.
Uncertainty samplers commit tokens using confidence thresholds, confidence gaps, or ranked-prefix entropy budgets, including Fast-dLLM \citep{wu2025fastdllm}, Fast-dLLM v2 \citep{wu2026fastdllmv2}, Fast-dLLM++ \citep{kasa2026fastdllmpp}, EB-Sampler \citep{benhamu2025eb}, SlowFast sampling \citep{wei2026slowfast}, Prophet \citep{li2026prophet}, and layerwise reliability rules \citep{he2026reliable}.
Caching and remasking methods reuse key--value states or revisit uncertain slots across iterations \citep{ma2025dkvcache,liu2025dllmcache,wang2025remdm,song2026sparsedllm,wang2026creditdecoding,hong2026wino}.
Dependency-aware schedulers directly penalize simultaneous unmasking of coupled sites via dilated one-dimensional spacing \citep{luxembourg2026plan}, attention conflict graphs or resistance metrics \citep{kim2026dapd,qi2026clad,mendelman2026grid}, directional uncertainty-weighted attention \citep{sahin2026adas}, mean-field predictive interaction estimates \citep{zoabi2026meanfield}, empirical shift probing \citep{oved2026measured}, auxiliary inconsistency heads \citep{fruytier2026pig}, and adaptive spatial horizons \citep{huang2026shore}.
Our framework unifies spatial scheduling and temporal coarsening under last-touch collision energy and explains empirically why raw dependency signals must pair with source-token reliability gating.\preprintonly{ Beyond inference-time scheduling, complementary efficiency and adaptation lines study parallel long-context compression \citep{xiong2025parallelcomp}, natural attention sparsity and streaming approximation \citep{deng2024sparse,addanki2023streaming}, infinite-prefix conditioning \citep{liang2025prefix}, RoPE circuit complexity \citep{chen2024ropecircuit}, looped multi-step in-context computation \citep{chen2024looped}, 1-bit network scaling \citep{daliri2025onebit}, categorical parameter-efficient fine-tuning and reward-driven adaptation \citep{li2026peft,yang2026pretraining,chu2023unbiased}, and accelerated first-order optimization \citep{song2023autolr,deng2024sgd}.}

\subsection{Information Geometry and Combinatorial Scheduling}
\label{app:rel-theory}

Our exact parallel-decoding error decomposition builds on multi-information (total correlation) \citep{watanabe1960correlation} and the chain rules of relative entropy and mutual information \citep{cover2006elements}, connecting recent diffusion sampling analyses \citep{li2025breaking,feng2025theoretical,lavenant2025error,dmitriev2026efficient,chen2026optimal,zhang2026generation} to the classical ANOVA and Efron--Stein orthogonal decomposition of multivariate functions \citep{hoeffding1948class,efron1981jackknife,odonnell2021analysis}.
In exponential-family graphical models \citep{wainwright2008graphical}, higher-order interaction hierarchies govern the geometry of product approximations \citep{amari2001hierarchy}, factor-graph message passing \citep{yedidia2005constructing,mezard2009information}, and conditional structure recovery in Ising models \citep{ravikumar2010ising,bresler2015ising}.
Zero second-order parallel collision maps directly onto unique-maximum hypergraph coloring \citep{cheilaris2012unique}\preprintonly{, connecting to task-relative hypergraph identifiability \citep{li2027hypergraph}, spectral interpolation and data--memory scaling laws \citep{cao2025bandlimited,yang2026spectrum,yang2025scaling}, and formal theories of mathematical generation and non-canonical reasoning jumps \citep{li2026flood,shi2026jump}}.
On the temporal side, fixed-order round coarsening obeys the quadrangle (Monge) inequality \citep{yao1980efficient,aggarwal1994monge,burkard1996monge}, linking fixed-order optimal step placement to classical dynamic programming \citep{bellman1957dynamic} and submodular interval coverage \citep{nemhauser1978submodular}, while global schedule reordering breaks convexity.

\subsection{Calibration and Attention Readout Geometry}
\label{app:rel-calib}

Our self-fill reliability threshold draws on strictly proper scoring rules \citep{brier1950verification,savage1971elicitation,gneiting2007proper} and the reliability--resolution decomposition of Brier loss \citep{murphy1973partition}.
Modern neural networks exhibit calibration gaps between top-1 probabilities and empirical correctness \citep{guo2017calibration}, studied extensively in generative question answering and language-model uncertainty estimation \citep{jiang2021calibration,kadavath2022know,kuhn2023semantic,tian2023calibration}; our threshold analysis motivates weighting early commits by $\alpha_j^\star = \max(0, 1 - 2\rho_j)$ as a reliability discount under imperfect calibration\preprintonly{, paralleling minimax recalibration limits and transfer-stable evaluation coresets \citep{li2026recalibrating,long2027coresets}}.

To measure token-to-token causal influence inside Transformers \citep{vaswani2017attention}, mechanistic interpretability demonstrates that raw attention weights alone misrepresent residual contributions (especially in the presence of attention sinks) and must be combined with value-vector norms and output projections \citep{abnar2020quantifying,kobayashi2020attention,elhage2021framework,ferrando2022measuring,olsson2022induction,mohebbi2023quantifying,xiao2024streamingllm}.\preprintonly{ Recent theoretical work further characterizes when attention weights are truly compressible beyond raw sparsity \citep{yang2026beyondsparse}, how value channels gaussianize quantization noise in KV caches \citep{li2027valuechannels}, how cross-layer key--value sharing trades read depth against broadcast depth \citep{li2027readdepth}, why kernel-level attention biases limit generalization \citep{ke2025curse}, how feature superposition and Birkhoff hyper-connection geometry organize overlapping hidden channels \citep{shi2026superposition,li2026birkhoff}, and what private or copyright-sensitive signals leak through attention weights, gradients, and generated outputs \citep{deng2023unmasking,li2023gradleak,chu2024copyright,li2026watermark}.}
On the systems side, IO-aware attention \citep{dao2022flashattention}\preprintonly{ and its fine-grained backward I/O complexity \citep{li2024ioattention}} and KV-cache management \citep{kwon2023pagedattention,zhang2023h2o,li2024snapkv} underscore why all compared schedulers must share an identical compacted KV engine when measuring wall-clock latency.
Finally, our empirical evaluation follows standard chain-of-thought math and program-synthesis protocols \citep{cobbe2021gsm8k,hendrycks2021math,chen2021humaneval,austin2021mbpp,wei2022cot,wang2023selfconsistency,gao2023pal,lightman2024lets,liu2023evalplus} paired with rigorous NLP significance testing, multiple-comparison adjustment, and prompt-clustered bootstrap inference \citep{mcnemar1947note,holm1979simple,efron1993bootstrap,koehn2004significance,bergkirkpatrick2012significance,dror2018hitchhiker}.

\section{Complete Mathematical Proofs}
\label{app:proofs}

\subsection{Finite-Alphabet KL Tangent Lemma}
\label{app:kl-tangent}

\begin{lemma}[Finite-alphabet bidirectional KL tangent expansion]
\label{lem:kl-tangent}
Let $\mu$ be a full-support distribution on a finite set $\mathcal{X}$, and let $p_\varepsilon(x) = \mu(x)\exp\{\varepsilon a(x) + O(\varepsilon^2)\}$ and $q_\varepsilon(x) = \mu(x)\exp\{\varepsilon b(x) + O(\varepsilon^2)\}$ be smooth positive families with $\EE_\mu[a] = \EE_\mu[b] = 0$.
Then as $\varepsilon \to 0$,
\begin{align}
\KL(p_\varepsilon \,\Vert\, q_\varepsilon) &= \frac{\varepsilon^2}{2}\,\EE_\mu\bigl[(a - b)^2\bigr] + O(|\varepsilon|^3), \nonumber\\
\KL(q_\varepsilon \,\Vert\, p_\varepsilon) &= \frac{\varepsilon^2}{2}\,\EE_\mu\bigl[(a - b)^2\bigr] + O(|\varepsilon|^3).
\label{eq:kl-tangent}
\end{align}
If $a(x) = b(x)$ for all $x \in \mathcal{X}$, both divergences decay as $O(\varepsilon^4)$.
\end{lemma}

\begin{proof}
Write $r_\varepsilon(x) = \log(p_\varepsilon(x)/q_\varepsilon(x)) = \varepsilon \Delta(x) + \varepsilon^2 \delta_2(x) + O(|\varepsilon|^3)$ with $\Delta = a - b$.
Since $\sum_x p_\varepsilon(x) e^{-r_\varepsilon(x)} = 1$, expanding $e^{-r} = 1 - r + \tfrac{1}{2}r^2 - \tfrac{1}{6}r^3 + O(r^4)$ yields $\EE_{p_\varepsilon}[r_\varepsilon] = \frac{1}{2}\EE_{p_\varepsilon}[r_\varepsilon^2] - \frac{1}{6}\EE_{p_\varepsilon}[r_\varepsilon^3] + O(\varepsilon^4)$.
Substituting $p_\varepsilon(x) = \mu(x)(1 + \varepsilon a(x) + O(\varepsilon^2))$ gives $\KL(p_\varepsilon \,\Vert\, q_\varepsilon) = \frac{\varepsilon^2}{2}\EE_\mu[\Delta^2] + O(|\varepsilon|^3)$, and swapping $p_\varepsilon, q_\varepsilon$ leaves $\Delta^2$ unchanged.
When $\Delta \equiv 0$, $r_\varepsilon = O(\varepsilon^2)$ forces $r_\varepsilon^2 = O(\varepsilon^4)$, proving $O(\varepsilon^4)$ scaling.
\end{proof}

\subsection{Formal Statement and Proof of \Thm{thm:spatial} and Structural Separations}

\paragraph{Formal setup.}
Let $\Omega = \prod_{i=1}^n \Omega_i$ be a finite sequence space with full-support product reference $\nu = \bigotimes_{i=1}^n \nu_i$ and exponential tilt
\begin{equation}
P_\varepsilon(x) = \exp\bigl\{\varepsilon f(x) - \psi(\varepsilon)\bigr\}\,\nu(x),
\label{eq:exp-tilt}
\end{equation}
where $f$ admits the unique orthogonal Efron--Stein decomposition $f(x) = \sum_{e \subseteq [n]} f_e(x)$ satisfying $\EE_\nu[f_e(X) \mid X_{e\setminus\{i\}}] = 0$ for all $i \in e$, with energies $a_e \coloneqq \|f_e\|_{L^2(\nu)}^2$ and spectral hypergraph $\calH(f) = ([n], \{e : |e| \ge 2,\, a_e > 0\}, a)$.
For an ordered schedule $\calT = (U_1, \dots, U_T)$ with prefixes $P_t = \bigcup_{u=1}^t U_u$ and revelation map $\tau(i) = t \iff i \in U_t$, let $Q_{\varepsilon, \calT}^{\orc}(x) \coloneqq \prod_{t=1}^T \prod_{i \in U_t} P_\varepsilon(x_i \mid x_{P_{t-1}})$, $\kappa_\tau(e) \coloneqq |\arg\max_{i \in e}\tau(i)|$, $\calC_\tau \coloneqq \{e \subseteq [n] : |e| \ge 2,\, \kappa_\tau(e) \ge 2\}$, and $E_{\calT}(f) \coloneqq \sum_{e \in \calC_\tau} a_e$.

\begin{theorem}[Formal version of \Thm{thm:spatial}: spatial last-touch law and unique-maximum coloring]
\label{thm:spatial-formal}
For fixed finite $(\Omega, \nu, f)$ and ordered partition $\calT$ with revelation map $\tau : [n] \to [T]$:
\begin{enumerate}[label=(\roman*),nosep,leftmargin=*]
  \item \emph{Bidirectional KL Hessian:} As $\varepsilon \to 0$, both $\KL(P_\varepsilon \,\Vert\, Q_{\varepsilon, \calT}^{\orc})$ and $\KL(Q_{\varepsilon, \calT}^{\orc} \,\Vert\, P_\varepsilon)$ equal $\tfrac{\varepsilon^2}{2}\, E_{\calT}(f) + O(|\varepsilon|^3)$, and both decay as $O(\varepsilon^4)$ whenever $E_{\calT}(f) = 0$.
  \item \emph{Unique-maximum characterization:} $E_{\calT}(f) = 0$ iff $\tau$ is a unique-maximum (UM) coloring \citep{cheilaris2012unique} of $\calH(f)$.
  Contiguous intervals admit $E_{\calT}(f) = 0$ in $\lceil\log_2(n{+}1)\rceil$ non-adjacent rounds via recursive median splitting, pairwise hypergraphs reduce to weighted Max-$T$-Cut complement, and the complete $k$-uniform hypergraph on $[n]$ ($2 \le k \le n$) requires exactly $n{-}k{+}2$ rounds.
\end{enumerate}
\end{theorem}

\begin{proof}[Proof of \Thm{thm:spatial-formal}]
Let $\Pi_A g(x) \coloneqq \EE_\nu[g(X) \mid X_A = x_A] = \sum_{e \subseteq A} g_e(x)$ denote orthogonal projection onto $A \subseteq [n]$ in $L^2(\nu)$.
Marginalizing $P_\varepsilon(x) = \exp\{\varepsilon f(x) - \psi(\varepsilon)\}\nu(x)$ gives $\left.\frac{\mathrm{d}}{\mathrm{d}\varepsilon}\log[P_\varepsilon(x_A)/\nu(x_A)]\right|_0 = \Pi_A f(x)$.
Hence for any coordinate $i \notin A$,
\begin{equation}
\begin{aligned}
&\left.\frac{\mathrm{d}}{\mathrm{d}\varepsilon}\log\frac{P_\varepsilon(x_i \mid x_A)}{\nu_i(x_i)}\right|_{\varepsilon=0} \\
&\quad = \Pi_{A \cup \{i\}} f(x) - \Pi_A f(x)
= \sum_{\substack{e \subseteq A \cup \{i\} \\ i \in e}} f_e(x).
\end{aligned}
\label{eq:cond-tangent}
\end{equation}
Summing~\eqref{eq:cond-tangent} over all rounds $t \in [T]$ and $i \in U_t$ with $A = P_{t-1}$ gives the tangent of $Q^{\orc}_{\varepsilon, \calT}$:
\begin{equation*}
b_{\calT}(x) = \sum_{t=1}^T \sum_{i \in U_t} \sum_{\substack{e \subseteq P_{t-1} \cup \{i\} \\ i \in e}} f_e(x).
\end{equation*}
A coordinate $i \in e$ contributes to $b_{\calT}$ iff $e \setminus \{i\} \subseteq P_{\tau(i)-1}$, i.e., iff $i$ is the unique maximizer of $\tau$ on $e$.
Thus every singleton and every $e \notin \calC_\tau$ appears once in $b_{\calT}$, whereas every $e \in \calC_\tau$ appears zero times, leaving $f(x) - b_{\calT}(x) = \sum_{e \in \calC_\tau} f_e(x)$.
By Efron--Stein orthogonality, $\EE_\nu[(f - b_{\calT})^2] = \sum_{e \in \calC_\tau} a_e = E_{\calT}(f)$, and \Lem{lem:kl-tangent} proves~(i).

For~(ii), since $a_e > 0$ on active hyperedges of $\calH(f)$, $E_{\calT}(f) = 0$ holds iff every active hyperedge has a unique maximum under $\tau$ (a UM coloring \citep{cheilaris2012unique}).
For contiguous intervals on $[n]$, recursive median splitting assigns $\lfloor(1+n)/2\rfloor$ to round $T = \lceil\log_2(n+1)\rceil$ and recurses on the two half-intervals in rounds $1, \dots, T-1$, ensuring no two adjacent positions share a round.
When $|e| = 2$, an edge ties iff both endpoints share a round, reducing $\min E_{\calT}(f)$ to weighted Max-$T$-Cut complement.
For the complete $k$-uniform hypergraph $K_n^{(k)}$, any color class with $\ge 2$ vertices cannot attain the maximum color on a $k$-subset containing both; thus at most one vertex may occupy each of the top $n-k+1$ rounds while at most $k-1$ vertices share round~$1$, giving exact round complexity $n - k + 2$.
\end{proof}

\begin{proposition}[Path vs.\ clique and $k$-parity separations]
\label{prop:separations}
\leavevmode
\begin{enumerate}[label=(\roman*),nosep,leftmargin=*]
  \item On $\{-1,+1\}^4$ under uniform $\nu$, let $f_{\mathrm{path}}(x) = x_1x_2 + x_2x_3 + x_3x_4$ and $f_{\mathrm{tri}}(x) = x_1x_2 + x_2x_3 + x_1x_3$. Both share identical degree totals and identical quadratic coefficients of permutation-averaged conditional mutual information. Yet $f_{\mathrm{path}}$ admits a $2$-round schedule with $O(\varepsilon^4)$ KL distortion, whereas every $2$-round schedule on $f_{\mathrm{tri}}$ incurs $\Theta(\varepsilon^2)$ distortion.
  \item For $P_\beta(x) \propto \exp(\beta \prod_{i=1}^k x_i)$ on $\{-1,+1\}^k$ ($\beta \neq 0$), the $2$-round schedule $U_1=\{1,\dots,k-1\}, U_2=\{k\}$ is globally exact ($\KL=0$), whereas properly coloring the fully conditioned pairwise interaction graph requires $k$ rounds.
\end{enumerate}
\end{proposition}

\begin{proof}
In~(i), both potentials have three unit-weight pairwise edges, so permutation averages of conditional mutual information have equal $\varepsilon^2$ coefficients; $f_{\mathrm{path}}$ is properly $2$-colored by $U_1=\{1,3\}, U_2=\{2,4\}$ ($E_{\calT}=0 \implies O(\varepsilon^4)$ by \Thm{thm:spatial}), whereas the triangle on $\{1,2,3\}$ forces $E_{\calT} \ge 1$ for every $2$-round schedule.
In~(ii), marginalizing out $X_k$ cancels the parity interaction by symmetry, making $X_1,\dots,X_{k-1}$ mutually independent so $Q^{\orc}_{\calT} = P_\beta$ identically; conditioned on any $k-2$ variables, the remaining pair interacts with coupling $\pm\beta \neq 0$, yielding the complete graph $K_k$ with chromatic number $k$.
\end{proof}

\subsection{Formal Statement and Proof of \Thm{thm:temporal}}

\paragraph{Formal setup.}
Given $\calT = (U_1, \dots, U_T)$, an $M$-step coarsening ($1 \le M \le T$) retains $M{-}1$ interior cuts $K = \{\tau_1, \dots, \tau_{M-1}\} \subseteq \{1, \dots, T{-}1\}$ ($\tau_0{=}0, \tau_M{=}T$), merging rounds into coarse batches $\widetilde{U}_m = \bigcup_{t=\tau_{m-1}+1}^{\tau_m} U_t$ to form $\calT/K$ with $\tilde{\tau}(i) = m \iff \tau(i) \in (\tau_{m-1}, \tau_m]$.
Let $Q^{(M)}_{\tau_{0:M}, \hat{q}}$ evaluate the oracle only at knots $\tau_{m-1}$ and sample each $X_i$ ($i \in \widetilde{U}_m$) independently from any $\calF_{\tau_{m-1}}$-measurable causal predictor $\hat{q}_i$.
For $1 \le s < t \le T$ and $0 \le a < b \le T$, define $I_{s,t}(\calT) \coloneqq \sum_{i \in U_t} I_P(X_i; X_{U_s} \mid X_{P_{s-1}}) \ge 0$, $\phi_{\calT}(a, b) \coloneqq \sum_{a < s < t \le b} I_{s,t}(\calT)$, and $\calE^\star_{\calT}(M) \coloneqq \min_{|K|=M-1} \sum_{m=1}^M \phi_{\calT}(\tau_{m-1}, \tau_m)$.
Under~\eqref{eq:exp-tilt}, let $h_{s,t}(\calT; f)$ sum $a_e$ over non-colliding $e \notin \calC_\tau$ whose unique latest coordinate lies in round $t$ and second-latest in round $s$, and define $E^\star(M; f) \coloneqq \min_{\tau:[n]\to[M]} E_\tau(f)$.

\begin{theorem}[Formal version of \Thm{thm:temporal}: spatial--temporal coalescing bridge and convexity dichotomy]
\label{thm:temporal-formal}
For every full-support $P$, schedule $\calT$, and cut set $K = \{\tau_1, \dots, \tau_{M-1}\}$:
\begin{enumerate}[label=(\roman*),nosep,leftmargin=*]
  \item \emph{Pythagorean identity and holding optimality:}
  \begin{equation*}
  \begin{aligned}
  &\KL\bigl(P \,\Vert\, Q^{(M)}_{\tau_{0:M}, \hat{q}}\bigr)
  = \TC_0(\calT) \\
  &\quad + \textstyle\sum_{m=1}^M \phi_{\calT}(\tau_{m-1}, \tau_m) \\
  &\quad + \textstyle\sum_{m=1}^M \sum_{i \in \widetilde{U}_m}
  \EE_P\bigl[\KL(p_{\tau_{m-1}, i} \,\Vert\, \hat{q}_{i})\bigr].
  \end{aligned}
  \end{equation*}
  The third term vanishes iff $\hat{q}_i = p_{\tau_{m-1}, i}$ $P$-a.s., so zero-order holding uniquely minimizes forward KL over causal predictors.
  \item \emph{Spatial--temporal coalescing bridge:} For every $f$,
  \begin{equation}
  E_{\calT/K}(f) = E_{\calT}(f) + \sum_{\substack{1 \le s < t \le T \\ K \cap [s, t) = \varnothing}} h_{s, t}(\calT; f).
  \label{eq:comb-bridge}
  \end{equation}
  As $\varepsilon \to 0$, $I_{s,t}(\varepsilon) = \frac{\varepsilon^2}{2} h_{s,t}(\calT; f) + O(|\varepsilon|^3)$, hence $\sum_{m=1}^M \phi_{\calT}(\tau_{m-1}, \tau_m) = \tfrac{\varepsilon^2}{2}(E_{\calT/K}(f) - E_{\calT}(f)) + O(|\varepsilon|^3)$.
  \item \emph{Fixed-order convexity vs.\ global non-convexity:} Because $\phi_{\calT}$ obeys the Monge inequality \citep{yao1980efficient,aggarwal1994monge,burkard1996monge}, $M \mapsto \calE^\star_{\calT}(M)$ is discrete convex (and retaining interior cuts defines a submodular coverage objective \citep{nemhauser1978submodular}), so every fixed-order $M \in [T]$ is supported by some $\lambda \ge 0$ in $\min_{M', K}\{\sum_m \phi_{\calT}(\tau_{m-1}, \tau_m) + \lambda M'\}$.
  Under free reordering, a $5$-variable uniform potential attains $E^\star(1..5; f) = (19, 5, 3, 0, 0)$ with $2E^\star(3) > E^\star(2) + E^\star(4)$, so no $\lambda \ge 0$ supports $M{=}3$ (persisting in exact forward KL for small $\varepsilon > 0$).
\end{enumerate}
\end{theorem}

\begin{proof}[Proof of \Thm{thm:temporal-formal}]
\textbf{(i) Pythagorean identity.}
Adding and subtracting $\sum_{t=1}^T\sum_{i\in U_t}\log p_{t-1,i}(X_i\mid X_{P_{t-1}})$ and $\sum_{m=1}^M\sum_{t=\tau_{m-1}+1}^{\tau_m}\sum_{i\in U_t}\log p_{\tau_{m-1},i}(X_i\mid X_{P_{\tau_{m-1}}})$ inside $\KL(P \,\Vert\, Q^{(M)}_{\tau_{0:M},\hat{q}})$ yields $\TC_0(\calT)$, plus for each $i \in U_t$ ($t \in (\tau_{m-1},\tau_m]$) the telescoping mutual information $\sum_{s=\tau_{m-1}+1}^{t-1} I_P(X_i; X_{U_s}\mid X_{P_{s-1}})$ (summing to $\phi_{\calT}(\tau_{m-1},\tau_m)$), plus $\EE_P[\KL(p_{\tau_{m-1},i}\,\Vert\,\hat{q}_{t-1,i})] \ge 0$ by $\calF_{\tau_{m-1}}$-measurability of $\hat{q}_{t-1,i}$, vanishing iff $\hat{q}_{t-1,i} = p_{\tau_{m-1},i}$ $P$-a.s.

\textbf{(ii) Spatial--temporal coalescing bridge.}
For any support $e \subseteq [n]$ with $|e| \ge 2$, if $e \in \calC_\tau$ then both maximizers remain tied under monotone $\tilde{\tau}$, so $e \in \calC_{\tilde{\tau}}$.
If $e \notin \calC_\tau$, $e$ has a unique latest coordinate $i^\star$ at round $t = \tau(i^\star)$ and second-latest round $s = \max_{j \in e\setminus\{i^\star\}}\tau(j) < t$, which collapse to $\tilde{\tau}(i^\star) = \tilde{\tau}(j^\star)$ iff $K \cap [s, t) = \varnothing$.
Summing $a_e$ over disjoint $(s, t)$ proves~\eqref{eq:comb-bridge}.
For the perturbation bridge, fix $1 \le s < t \le T$ and $i \in U_t$.
Subtracting~\eqref{eq:cond-tangent} at $A = P_s$ and $A = P_{s-1}$ gives
\begin{equation*}
\begin{aligned}
g_{s, i}(x)
&\coloneqq \left.\frac{\mathrm{d}}{\mathrm{d}\varepsilon}\log\frac{P_\varepsilon(x_i \mid x_{P_s})}{P_\varepsilon(x_i \mid x_{P_{s-1}})}\right|_{\varepsilon=0} \\
&= \sum_{\substack{i \in e \\ \max_{j \in e \setminus \{i\}} \tau(j) = s}} f_e(x).
\end{aligned}
\end{equation*}
Applying \Lem{lem:kl-tangent} conditioned on $x_{P_s}$ and averaging over $P_\varepsilon(x_{P_s}) = \nu(x_{P_s}) + O(|\varepsilon|)$ yields $I_{P_\varepsilon}(X_i; X_{U_s} \mid X_{P_{s-1}}) = \frac{\varepsilon^2}{2}\sum_{i \in e,\, \max_{j \in e\setminus\{i\}}\tau(j)=s} a_e + O(|\varepsilon|^3)$.
Summing over $i \in U_t$ yields $I_{s,t}(\varepsilon) = \frac{\varepsilon^2}{2}h_{s,t}(\calT;f) + O(|\varepsilon|^3)$, and summing over all $(s,t)$ with $K \cap [s,t)=\varnothing$ establishes Part~(ii).

\textbf{(iii) Monge convexity and global non-convexity.}
For $0 \le a \le a' < b \le b' \le T$, $\phi_{\calT}(a,b') + \phi_{\calT}(a',b) - \phi_{\calT}(a,b) - \phi_{\calT}(a',b') = \sum_{s=a+1}^{a'}\sum_{t=b+1}^{b'} I_{s,t}(\calT) \ge 0$, verifying the Monge quadrangle inequality \citep{yao1980efficient}.
Let $0 = a_0 < a_1 < \dots < a_{M-1} = T$ and $0 = b_0 < b_1 < \dots < b_{M+1} = T$ be optimal knot sequences attaining $\calE^\star_{\calT}(M{-}1)$ and $\calE^\star_{\calT}(M{+}1)$ ($M{-}1$ and $M{+}1$ coarse blocks, respectively).
Since $a_0 = b_0 < b_1$ while $a_{M-1} = b_{M+1} > b_M$, let $j \in \{0, \dots, M{-}2\}$ be the smallest index satisfying $a_{j+1} \ge b_{j+2}$; by minimality of $j$, $a_j < b_{j+1} < b_{j+2} \le a_{j+1}$.
Exchanging tails at $j$ constructs two valid $M$-block partitions $(a_0,\dots,a_j,b_{j+2},\dots,b_{M+1})$ and $(b_0,\dots,b_{j+1},a_{j+1},\dots,a_{M-1})$ replacing intervals $(a_j, a_{j+1})$ and $(b_{j+1}, b_{j+2})$ by $(a_j, b_{j+2})$ and $(b_{j+1}, a_{j+1})$.
Applying the Monge inequality to $a_j < b_{j+1} < b_{j+2} \le a_{j+1}$ gives $\phi_{\calT}(a_j, b_{j+2}) + \phi_{\calT}(b_{j+1}, a_{j+1}) \le \phi_{\calT}(a_j, a_{j+1}) + \phi_{\calT}(b_{j+1}, b_{j+2})$, whence $2\calE^\star_{\calT}(M) \le \calE^\star_{\calT}(M{-}1) + \calE^\star_{\calT}(M{+}1)$.
Thus $M \mapsto \calE^\star_{\calT}(M)$ is discrete convex and every $M \in [T]$ is supported by any $\lambda \in [\calE^\star_{\calT}(M){-}\calE^\star_{\calT}(M{+}1),\, \calE^\star_{\calT}(M{-}1){-}\calE^\star_{\calT}(M)] \cap [0,\infty)$.

For global reordering, take $n=5$ binary variables on $\{-1,+1\}^5$ under uniform $\nu$ with $f(x) = \sum_e \sqrt{a_e}\prod_{i \in e} x_i$ and nonzero weights:
$a_{\{1,4\}}=3$; $a_{\{2,4\}}=a_{\{3,4\}}=a_{\{4,5\}}=a_{\{1,2,5\}}=2$; $a_{\{1,2\}}=a_{\{1,3\}}=a_{\{2,3\}}=a_{\{1,5\}}=a_{\{2,5\}}=a_{\{1,3,5\}}=a_{\{2,3,4\}}=a_{\{2,3,5\}}=1$.
Exhaustive evaluation over all $541$ ordered partitions of $[5]$ yields exact minima:
$M=1$: $\tau=(1,1,1,1,1) \implies E^\star(1)=19$;
$M=2$: $\tau=(1,1,1,2,2)$ collides only on $\{1,2\},\{1,3\},\{2,3\},\{4,5\} \implies E^\star(2)=5$;
$M=3$: $\tau=(1,2,2,3,3)$ collides only on $\{2,3\},\{4,5\} \implies E^\star(3)=3$;
$M=4$: $\tau=(3,4,2,1,2)$ pairs only $\{3,5\}$ (which has $a_{\{3,5\}}=0$, while every active $3$-edge containing $\{3,5\}$ has a strictly later vertex) $\implies E^\star(4)=0$;
$M=5$: $\tau=(1,2,3,4,5) \implies E^\star(5)=0$.
Thus $2E^\star(3) = 6 > 5 = E^\star(2) + E^\star(4)$: beating $M=2$ requires $\lambda \le 2$ while beating $M=4$ requires $\lambda \ge 3$.
By \Thm{thm:spatial} and finiteness of ordered partitions, the strict gap persists in exact oracle forward KL for small $\varepsilon > 0$ (verified directly at $\varepsilon = 0.02$ with gap $7.56\times 10^{-5}$).
\end{proof}

\begin{figure*}[t]
  \centering
  \includegraphics[width=\textwidth]{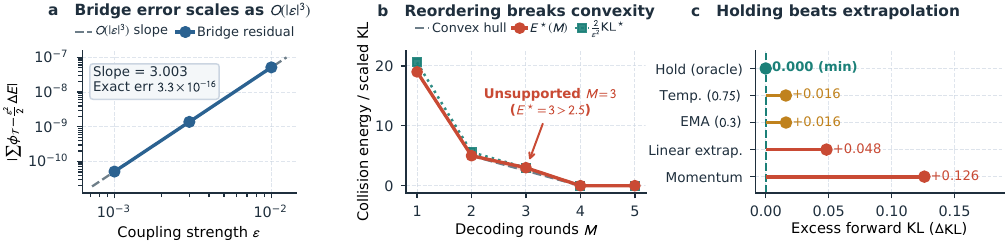}
  \caption{\textbf{Exact finite-state verification of \Thm{thm:temporal}.}
  \textbf{(a)}~Temporal bridge residual scales as $O(|\varepsilon|^3)$ (slope $3.003$; combinatorial error $3.3 \times 10^{-16}$).
  \textbf{(b)}~Global reordering over $541$ partitions breaks convexity at $M{=}3$, persisting at $\varepsilon{=}0.02$.
  \textbf{(c)}~Every causal extrapolation rule increases exact forward KL above zero-order holding.}
  \label{fig:theory}
\end{figure*}

\subsection{Brier Overreaction Identity}
\label{app:brier-dualmask}

\begin{proposition}[Stepwise Brier overreaction identity]
\label{prop:brier-dualmask}
For consecutive conditionals $q_{m-1,i}, q_{m,i}$ on a waiting slot $i$ with target $Y_i$ and one-hot $e_{Y_i}$, the Brier score \citep{brier1950verification} reduction obeys
\begin{equation*}
B(q_{m-1,i}, Y_i) - B(q_{m,i}, Y_i) = J_{m,i} - O_{m,i},
\end{equation*}
where $J_{m,i} = \|q_{m,i} - q_{m-1,i}\|_2^2$ and $O_{m,i} = 2\langle q_{m,i} - q_{m-1,i}, q_{m,i} - e_{Y_i}\rangle$.
\end{proposition}

\begin{proof}
Expanding $\|(q_{m-1,i}-q_{m,i}) + (q_{m,i}-e_{Y_i})\|_2^2 - \|q_{m,i}-e_{Y_i}\|_2^2$ yields the identity directly.
\end{proof}

\section{Deferred Feasibility Characterization and Continuum Horizon Heuristic}
\label{app:certificates}

\subsection{Exact Interval-Hitting Feasibility}
By \Thm{thm:temporal}(i), an $M$-step coarsening achieves total forward KL $\le \eta$ iff $\TC_0(\calT) + \calE^\star_{\calT}(M) \le \eta$.
When $\TC_0(\calT)=0$, zero coarsening error ($\eta=0$) holds iff the cut set $K$ hits every active interval $[s,t)$ with $I_{s,t} > 0$, requiring at least $M \ge m_{\max}(\calT) + 1$ steps where $m_{\max}(\calT)$ is the maximum number of pairwise disjoint active intervals $[s_q, t_q)$.

\subsection{Continuum Small-Step Curvature Heuristic}
\label{app:continuum}
Modeling local innovation density $\rho(u) > 0$ along a monotone reparameterization $u(s)$ ($u(0)=0, u(1)=1$) evaluated at $M$ uniform steps gives $\mathcal{J}_{\mathrm{cont}}(M, u) = \frac{\varepsilon^2}{2M}\int_0^1 \rho(u)\dot{u}^2\,\mathrm{d}s + \lambda M$.
By Cauchy--Schwarz, equalizing $\sqrt{\rho(u)}\dot{u} = \int_0^1 \sqrt{\rho(v)}\,\mathrm{d}v \eqqcolon I_\rho$ minimizes the integral to $I_\rho^2$, yielding the continuous scaling $M^\star_{\mathrm{cont}}(\lambda) = \frac{|\varepsilon| I_\rho}{\sqrt{2\lambda}} \propto 1/\sqrt{\lambda}$.

\section{Proofs of Adaptive Separation and Self-Fill Reliability}
\label{app:cond-proofs}

\subsection{Formal Statement and Proof of \Thm{thm:adaptive-sep} ($\Omega(B)$ Static-vs.-Adaptive Separation)}

\begin{theorem}[Formal version of \Thm{thm:adaptive-sep}: $\Omega(B)$ static-vs.-adaptive separation]
\label{thm:adaptive-sep-formal}
For every $B \ge 3$, every $\beta > 0$, and sufficiently small $\gamma > 0$, consider $(X_0, X_1, \dots, X_B)$ with binary spins $X_{1:B} \in \{-1, +1\}^B$, where $X_0$ picks $\{u,v\} \subset [B]$ uniformly at random and $\log P(x_{1:B} \mid X_0{=}\{u,v\}) = \beta x_u x_v + \gamma(x_u + x_v) - \log Z$.
Every static schedule with $T \le B$ rounds suffers $\TC_0(\calT) > 0$, forcing $T = B{+}1$ for static exactness.
Conversely, revealing $X_0$, unmasking $[B]\setminus\{v\}$ in parallel, and reserving only $\{v\}$ for round~$3$ achieves $\TC_0 = 0$ in $T = 3$ rounds.
\end{theorem}

\begin{proof}[Proof of \Thm{thm:adaptive-sep-formal}]
Let $B \ge 3$, let $X_0$ be uniform over the $N = \binom{B}{2}$ unordered pairs $\{u,v\} \subset [B]$, and let
$\log P(x_{1:B} \mid X_0{=}\{u,v\}) = \beta x_u x_v + \gamma(x_u + x_v) - \log Z_c$ on binary spins $x_{1:B} \in \{-1,+1\}^B$ with $\beta > 0$ and $\gamma > 0$.
Note that $B \ge 3$ is necessary: at $B = 2$, $X_0 \equiv \{1,2\}$ is deterministic and the static schedule $U_1=\{0,1\}, U_2=\{2\}$ is exact.
\begin{enumerate}[label=(\arabic*),nosep,leftmargin=*]
  \item \emph{Every static schedule with $T \le B$ rounds has $\TC_0(\calT) > 0$:}
  Because there are $B+1$ variables and $T \le B$ rounds, by the pigeonhole principle some round $U_t$ contains at least two distinct coordinates $\{a, b\} \subseteq U_t$.
  By monotonicity of conditional mutual information, $\EE[\TC_P(X_{U_t} \mid X_{P_{t-1}})] \ge I_P(X_a; X_b \mid X_{P_{t-1}})$.
  \emph{Case 1 ($a, b \in [B]$):}
  If $0 \in P_{t-1}$, then on the positive-probability event $\{X_0 = \{a,b\}\}$ (mass $1/N$), $X_a$ and $X_b$ remain coupled via $\beta x_a x_b$ independently of all other coordinates in $P_{t-1}\setminus\{0\}$, giving $I_P(X_a; X_b \mid X_{P_{t-1}}) > 0$.
  If $0 \notin P_{t-1}$, let $S = P_{t-1} \subseteq [B]\setminus\{a,b\}$ have size $k = |S| \le B - 2$, and evaluate at the all-ones prefix $X_S = \mathbf{1}_k$ first for $\gamma = 0$.
  Let $r \coloneqq \tanh\beta \in (0, 1)$.
  At $\gamma = 0$, given $X_0 = \{u,v\}$, each coordinate outside $\{u,v\}$ is an independent uniform Rademacher bit while $P(x_u, x_v \mid X_0{=}\{u,v\}) = \tfrac{1}{4}(1 + r x_u x_v)$.
  Consequently $P(X_S = \mathbf{1}_k \mid X_0 = \{u,v\}) = 2^{-k}(1 + r)$ if $\{u,v\} \subseteq S$ (there are $\binom{k}{2}$ such pairs) and $2^{-k}$ otherwise, giving normalizing denominator $D \coloneqq N + r\binom{k}{2}$ in the posterior over $X_0$.
  Direct marginalization yields $\EE[X_a \mid X_S = \mathbf{1}_k] = \EE[X_b \mid X_S = \mathbf{1}_k] = \frac{kr}{D}$ (from the $k$ pairs joining $a$ or $b$ to $S$), and $\EE[X_a X_b \mid X_S = \mathbf{1}_k] = \frac{r}{D}$ (solely from the pair $X_0 = \{a,b\}$, since every other pair yields zero expectation for $X_a X_b$ at $\gamma = 0$).
  Therefore, at $\gamma = 0$,
  \begin{equation*}
  \mathrm{Cov}(X_a, X_b \mid X_S = \mathbf{1}_k) = \frac{r(D - r k^2)}{D^2}.
  \end{equation*}
  Since $k \le B - 2$ and $r \in (0, 1)$,
  \begin{equation*}
  \begin{aligned}
  D - r k^2 &= \binom{B}{2} - r\frac{k(k+1)}{2} \\
  &> \binom{B}{2} - \binom{B-1}{2} = B - 1 > 0,
  \end{aligned}
  \end{equation*}
  so $\mathrm{Cov}(X_a, X_b \mid X_S = \mathbf{1}_k) > 0$ strictly at $\gamma = 0$.
  By continuity over the finitely many choices of $S \subseteq [B]\setminus\{a,b\}$, $\mathrm{Cov}(X_a, X_b \mid X_S = \mathbf{1}_k) > 0$ persists for all sufficiently small $\gamma > 0$ (depending only on $B$ and $\beta$), forcing $I_P(X_a; X_b \mid X_S) > 0$.
  \emph{Case 2 ($a = 0, b \in [B]$):}
  Let $S = P_{t-1} \subseteq [B]\setminus\{b\}$ and evaluate on $X_S = \mathbf{1}_k$.
  For any $\gamma > 0$, given $X_0 = \{u,v\}$, $\EE[X_b \mid X_0{=}\{u,v\}, X_S{=}\mathbf{1}_k]$ equals $0$ whenever $b \notin \{u,v\}$, whereas for $b \in \{u,v\}$ it equals $\tanh(\gamma + \beta) > 0$ if the partner lies in $S$ and $\frac{\sinh(2\gamma)}{\cosh(2\gamma) + e^{-2\beta}} > 0$ if the partner lies outside $S$.
  Because $B \ge 3$ and $P(X_S = \mathbf{1}_k \mid X_0 = \{u,v\}) > 0$ for every pair, both events $\{b \in X_0\}$ and $\{b \notin X_0\}$ retain strictly positive posterior probability given $X_S = \mathbf{1}_k$, so $X_0$ and $X_b$ are conditionally dependent and $I_P(X_0; X_b \mid X_S) > 0$.
  Hence every static schedule with $T \le B$ satisfies $\TC_0(\calT) > 0$, forcing $T = B+1$ for exact zero collision error.
  \item \emph{Adaptive 3-round exactness:}
  Round~$1$ reveals $X_0 = \{u,v\}$ alone (singleton, $\TC = 0$).
  Conditioned on $X_0 = \{u,v\}$, the $B-1$ variables $[B]\setminus\{v\}$ factorize exactly as $P(x_u \mid X_0)\prod_{w \notin \{u,v\}} \frac{1}{2}$, so unmasking all $B-1$ positions in Round~$2$ incurs $\TC = 0$.
  Round~$3$ reveals the singleton reserved partner $\{v\}$ ($\TC = 0$).
  Total conditional collision divergence is identically zero in $T = 3$ rounds for all $B \ge 3$.
\end{enumerate}
Exhaustive numerical verification (\texttt{verify\_conditional\_collision\_theory.py}) confirms $\TC_0 > 0$ across all $51/51$ static schedules ($T \le 3$) at $B{=}3$ ($\min \TC_0 = 2.18 \times 10^{-3}$) and all $421/421$ static schedules ($T \le 4$) at $B{=}4$ ($\min \TC_0 = 1.46 \times 10^{-3}$), versus $< 10^{-15}$ for adaptive $3$-round reservation, and verifies the closed-form covariance identity $\frac{r(D-rk^2)}{D^2}$ to $10^{-15}$ across $B \in \{3, 4, 5\}$.
\end{proof}

\subsection{Formal Statement and Proof of \Prop{prop:selffill-phase} (Self-Fill Brier Threshold)}

\begin{proposition}[Formal version of \Prop{prop:selffill-phase}: self-fill Brier threshold and linear shrinkage]
\label{prop:selffill-phase-formal}
Consider a binary dependency $X_j \to X_i$ with $P(X_i{=}1 \mid X_j{=}1) = \tfrac{1}{2}+c$, $P(X_i{=}1 \mid X_j{=}0) = \tfrac{1}{2}-c$ ($c \in (0, \tfrac{1}{2}]$), and self-fill error rate $\rho_j = P(X_j \neq \hat{x}_j) \in [0,\tfrac{1}{2}]$; relabel $\hat{x}_j{=}1$ without loss of generality.
Relative to $q_0 = \tfrac{1}{2}$, raw KL shift $\KL(q_1 \,\Vert\, q_0)$ from self-filling $\hat{x}_j$ stays strictly positive and constant for all $\rho_j$, yet expected scalar Brier gain on $X_i$ equals $\EE[\Delta\mathrm{Brier}_{\mathrm{self}}] = c^2(1 - 4\rho_j)$.
Thus unguarded self-fill worsens Brier loss below $q_0$ whenever $\rho_j > \tfrac{1}{4}$ (calibrated $p_{\max}(j) < 0.75$), and incurs excess Brier loss $+4c^2\rho_j^2$ relative to the masked marginal $m = \tfrac{1}{2} + c(1{-}2\rho_j)$.
Linear shrinkage $q_\alpha = \tfrac{1}{2} + \alpha c$ is uniquely minimized at $\alpha_j^\star = \max(0, 1 - 2\rho_j)$, recovering $m$ with gain $c^2(1 - 2\rho_j)^2$ over $q_0$.
\end{proposition}

\begin{proof}[Proof of \Prop{prop:selffill-phase-formal}]
Without loss of generality let $\hat{x}_j = 1$ with $P(X_j{=}1) = 1 - \rho_j$ and $P(X_j{=}0) = \rho_j$, so the true masked marginal is $m \coloneqq P(X_i{=}1) = \tfrac{1}{2} + c(1 - 2\rho_j)$.
Against the fixed uninformed baseline $q_0 = \tfrac{1}{2}$, $\EE[(X_i - q_0)^2] = \tfrac{1}{4}$.
For any linear trust-shrunk forecast $q_\alpha = \tfrac{1}{2} + \alpha c$ ($\alpha \in [0,1]$, with unguarded self-fill at $\alpha = 1$),
\begin{equation*}
\begin{aligned}
\EE[(X_i - q_\alpha)^2]
&= \mathrm{Var}(X_i) + (q_\alpha - m)^2 \\
&= \tfrac{1}{4} - c^2(1 - 2\rho_j)^2 \\
&\quad + c^2(\alpha - 1 + 2\rho_j)^2 \\
&= \tfrac{1}{4} - c^2\bigl(2\alpha(1 - 2\rho_j) - \alpha^2\bigr).
\end{aligned}
\end{equation*}
Setting $\alpha = 1$ gives exact expected scalar Brier gain over $q_0$ equal to $\EE[\Delta\mathrm{Brier}_{\mathrm{self}}] = c^2(1 - 4\rho_j)$, which crosses zero at $\rho_j = \tfrac{1}{4}$ and turns strictly negative for $\rho_j > \tfrac{1}{4}$ even though $\KL(\mathrm{Bern}(\tfrac{1}{2}+c) \,\Vert\, \mathrm{Bern}(\tfrac{1}{2})) > 0$ is invariant to $\rho_j$.
Relative to the true masked marginal $m$, unguarded self-fill incurs expected excess Brier loss $\EE[(X_i - q_1)^2] - \EE[(X_i - m)^2] = (q_1 - m)^2 = 4c^2\rho_j^2 \ge 0$ (equivalently gain $-4c^2\rho_j^2 \le 0$).
Minimizing $(q_\alpha - m)^2$ over $\alpha \in [0,1]$ uniquely yields $\alpha_j^\star = \max(0, 1 - 2\rho_j)$, which recovers $q_{\alpha^\star} = m$ with non-negative Brier gain $c^2(1 - 2\rho_j)^2 \ge 0$ over $q_0$.
\end{proof}

\subsection{Sub-Additivity of Value-Sensitive Group Influence}
For every head $h$, query $i$, and disjoint source subsets $A_1, A_2$, let $\delta_{h,i}(A) \coloneqq \sum_{j \in A} A_{hij}(v_{hj} - o_{hi})$.
By Minkowski's inequality across heads and coordinates,
$\sqrt{D_i(A_1 \cup A_2)} = \bigl(\tfrac{1}{H}\sum_h \|\delta_{h,i}(A_1) + \delta_{h,i}(A_2)\|_2^2\bigr)^{1/2} \le \sqrt{D_i(A_1)} + \sqrt{D_i(A_2)}$,
so $\widetilde{D}_i(A) \le \sum_{j \in A} \widetilde{D}_{\mathrm{pair}}(i, j)$ everywhere, with strict sub-additivity whenever source vectors $v_{hj} - o_{hi}$ share non-collinear or cancelling components.

\section{Experimental Setup and Implementation Details}
\label{app:protocols}

\subsection{Backbone Architecture Alignment and KV-Cache Isolation}
We evaluate two heterogeneous open-weights masked diffusion backbones under identical inference engines:
\begin{itemize}[leftmargin=*,itemsep=0.35ex]
  \item \textbf{\texttt{GSAI-ML/LLaDA-8B-Instruct}} \citep{nie2025llada}: 32-layer bidirectional Transformer ($32$ query/KV heads, $d_{\mathrm{model}}=4096$, SwiGLU, FP32 RoPE, non-shifted logits where position $i$ predicts token $i$, \texttt{mask\_id} $= 126336$).
  \item \textbf{\texttt{Dream-org/Dream-v0-Instruct-7B}} \citep{ye2025dream}: 28-layer Qwen2.5-based bidirectional Transformer ($28$ query heads, $4$ GQA KV heads, biased QKV projections, native BF16 RoPE, \emph{shifted logits} where raw output position $i-1$ predicts token $i$, \texttt{mask\_id} $= 151666$).
\end{itemize}

\paragraph{Boundary-aware shift alignment and approximate KV caching.}
On \texttt{Dream-7B}, naively slicing $[s, s+B)$ and shifting inside the block corrupts the leading token $s$ at every block boundary.
Our shared block-cache adapter preserves exact shift-index alignment: on full-canvas prefill we slice raw logits at $[s-1, s+B-1)$, and on incremental block steps we evaluate the $(B+1)$-token window $[s-1, s+B)$ (refreshing slot $s-1$ upon block transitions) and slice the first $B$ positions.
In our uncached parity check, this alignment matches full-sequence HuggingFace decoding on $98.83\%$ of top-1 tokens (mean block-0 logit difference $0.157$); incremental block KV caching remains approximate (mean cached-vs.-uncached logit shift $1.388$) and is shared identically across all compared decoders, with a per-row active mask isolating completed sequences from active peers in the same batch.

\subsection{Frozen Design Constants and Official Baseline Alignment}
All experiments across both backbones and all four benchmarks share a single frozen set of internal design constants (never retuned per task or per backbone):
\begin{itemize}[leftmargin=*,itemsep=0.35ex]
  \item \textbf{\methodfree{} horizon and saturating budget}: $c_{\mathrm{curv}} = 19.5$, $\gamma_\infty = 2.6$, block width $B = 32$, $\tau_0 = 0.095$, $\kappa_{\mathrm{tail}, 0} = 1.5$, scaled via $\zeta_\lambda = (\lambda / c_{\mathrm{curv}})^3$ as $\tau_{\mathrm{det}}(\lambda) = \tau_0 / (1 + \zeta_\lambda)$ and $\kappa_{\mathrm{tail}}(\lambda) = \kappa_{\mathrm{tail}, 0}(1 + \zeta_\lambda)$.
  \item \textbf{\methodfree{} horizon DP and screening weights}: $(\kappa_{\mathrm{card}}, w_{\mathrm{u}}, \gamma_{\mathrm{mi}}, \rho_{\mathrm{mi}}) = (4.0, 0.22, 3.2, 0.35)$, $\gamma_{\mathrm{intra}} = 2.4$, $\gamma_{\mathrm{cross}} = 0.08$, $\eta_{\mathrm{scr}} = 0.28$, $\xi_{\min} = 1.8$, $\alpha_{\mathrm{self}} = 0.35$.
  \item \textbf{\methodres{} exact fast and high-accuracy specification}: denominator floor $\epsilon = 10^{-6}$ in $\widetilde{D}_i(A)$; high-accuracy admission uses~\eqref{eq:lt-score} with $(\tau, \beta_{\mathrm{lt}}) = (0.76, 0.95)$ and $(0.84, 0.35)$. Fast/mid-budget mode ($T_{\blk} \in \{5, 6, 7, 13\}$) computes outgoing source bonus $b_j = \min(2.5,\, \alpha_j^\star \sum_{i \in M_t \setminus \{j\}} \widetilde{D}_{\mathrm{pair}}(i,j)\min(H_i, 2))$ and priority cost $\rho_j^{\mathrm{dp}} = \ell_j + 0.35 H_j - \eta_{\mathrm{src}} b_j$. Whenever $d = T_{\blk}{-}1{-}t \le 5$ and $2^d - 1 < B$, a spacing-heuristic DP (weights $(4.0, 0.22, 3.2, 0.0)$ with zero 1D distance term) selects anchors capping residual spans at $2^d - 1$; if empty, it seeds the minimum-$\rho_j^{\mathrm{dp}}$ masked slot. Greedy expansion then ranks masked candidates by $\mathrm{score}(i \mid A_t) + 0.15\,b_i$ and admits a candidate if either $\mathrm{score}(i \mid A_t) \ge \log\tau_{\mathrm{fast}}$ or it is non-adjacent to $A_t$, has $\ell_i \le 1.15$, and satisfies the running entropy-bounded sum $\sum_{s \in A_t \cup \{i\}} H_s - \max_{s \in A_t \cup \{i\}} H_s + 0.35 H_i \le \gamma_{\mathrm{ent}}$. Constants: fixed $T{=}5$ Pair uses $(\tau_{\mathrm{fast}}, \beta_{\mathrm{lt}}, \eta_{\mathrm{src}}, \gamma_{\mathrm{ent}}) = (0.86, 0.45, 0.25, 1.90)$; \methodres{}-Adapt ($T{=}5$ at $B{=}32$, $T{=}6$ at $B{=}64$) uses tightened $(0.92, 0.55, 0.25, 1.35)$ plus cross-block credit banking (up to $2$ saved steps spent when residual max risk $\ge 0.18$); $T{=}7$ uses $(0.84, 0.40, 0.25, 1.40)$; $T{=}13$ uses $(0.82, 0.38, 0.25, 0.85)$.
  \item \textbf{Official baseline alignment}: \textbf{Native Top-$K$} uses official backbone remasking (negative entropy on \texttt{Dream}, low confidence on \texttt{LLaDA}) at $T{=}5$ ($T{=}6$ at $B{=}64$); \textbf{DUS} \citep{luxembourg2026plan} implements exact dilated levels ($\text{base}{=}2, \text{skip}{=}1$, merged final level); \textbf{EB-Sampler} \citep{benhamu2025eb} uses the ranked-prefix joint entropy budget $\gamma{=}2\text{ bits} = 2\ln 2\text{ nats}$; \textbf{CB+Spacing} ($\tau{=}0.50$) and \textbf{EB+Spacing} ($\gamma{=}2\text{ bits}$) follow \citet{luxembourg2026plan} Sec.~4.4 ($\text{start\_stride}{=}8$); \textbf{Fast-dLLM} \citep{wu2025fastdllm} sweeps $\tau \in \{0.50, 0.60, 0.70, 0.80, 0.85, 0.90, 0.95\}$; \textbf{ReMDM} \citep{wang2025remdm} applies confidence-guided remasking ($\eta{=}0.04, t_{\mathrm{on}}{=}0.7, t_{\mathrm{off}}{=}0.3$) at $T{=}8$; \textbf{DAPD} \citep{kim2026dapd} peels a greedy maximal independent set on the symmetrized late-layer attention conflict graph ($\tau_{\mathrm{conf}}{=}0.85, \tau_{\mathrm{dep}}{=}0.05$); \textbf{ADAS} \citep{sahin2026adas} implements exact Eq.~3 ($c_i - 40\sum_{s\in S}A_{is}(1{-}c_s)$) using final-layer mean attention ($L{=}n_{\mathrm{layers}}{-}1$) while keeping the base Top-$K$ ($T{=}5$) or Fast-dLLM ($\tau{=}0.90$) stopping quota unchanged.
\end{itemize}

\subsection{Benchmark Evaluation and Statistical Protocol}
\begin{itemize}[leftmargin=*,itemsep=0.35ex]
  \item \textbf{Counterfactual split probe (\Sec{sec:stage-a})}: $341$ mid-decoding states ($144$ prompts, $2{,}952$ triples) on \texttt{Dream-7B} and $366$ states ($142$ prompts, $3{,}204$ triples) on \texttt{LLaDA-8B}, sampled from $64$ GSM8K, $48$ MATH, and $32$ MBPP development trajectories, scoring $9$ matched-quota split policies (including two random controls) against a $32$-step sequential teacher. Within-state Spearman correlations use average-rank tie handling with prompt-clustered percentile bootstrap $95\%$ intervals ($B{=}5{,}000$, seed~$0$).
  \item \textbf{GSM8K} \citep{cobbe2021gsm8k} ($1{,}319$ test, 4-shot CoT, $L=256$): deterministic pre-stop answer extraction (\texttt{\#\#\#\#}, \texttt{\textbackslash boxed\{\}}, final numeric token) with exact rational comparison.
  \item \textbf{MATH-500} \citep{hendrycks2021math,lightman2024lets} ($500$ test, 4-shot, $L=256$): \texttt{\textbackslash boxed\{\}} extraction verified via symbolic equivalence in a $2$-second bounded subprocess (\texttt{math\_verify} with rational fallback).
  \item \textbf{HumanEval} \citep{chen2021humaneval} ($164$ test, 0-shot) and \textbf{MBPP} \citep{austin2021mbpp} ($500$ original test split, 3-shot), evaluated at $L=512$ on \texttt{Dream-7B} and $L=256$ on \texttt{LLaDA-8B}: strict pre-stop token slicing before code-fence extraction and AST sanitization, executed inside an OS-limited subprocess ($3$-second timeout, process-group termination, post-assertion completion sentinel).
  \item \textbf{Statistical inference}: Every operating point reports item-level binomial standard errors (macro standard errors propagate independent task variances as $\frac{1}{4}\sqrt{\sum_{t=1}^4 \mathrm{SE}_t^2}$); paired accuracy comparisons use exact two-sided McNemar tests \citep{mcnemar1947note} with Holm--Bonferroni correction \citep{holm1979simple} across each four-task benchmark family per backbone.
\end{itemize}

\section{Extended Empirical Results and Diagnostics}
\label{app:extended}

This appendix provides the full per-benchmark operating curves and full-width two-decimal diagnostic tables supporting \Sec{sec:experiments}, keeping every exhibit paired with its subsection in standard two-column ACL format.

\subsection{Per-Benchmark Operating Curves}
\label{app:per-task-curves}

\begin{figure*}[t]
  \centering
  \includegraphics[width=\textwidth]{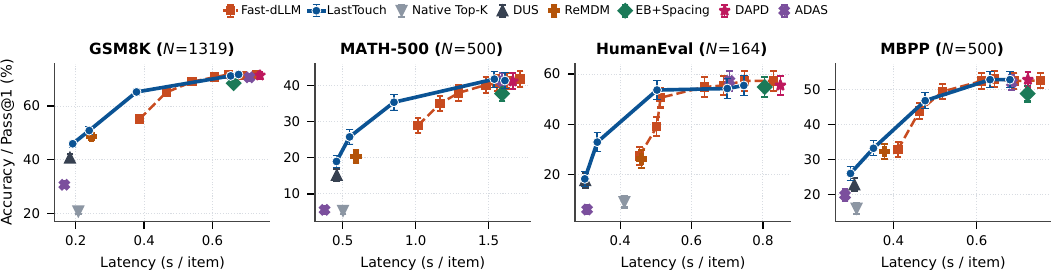}
  \vspace{-6pt}
  \caption{\textbf{Per-benchmark quality--latency curves on \texttt{Dream-7B} (mean $\pm 1$ SE).}}
  \label{fig:app-per-task-dream}
\end{figure*}

\begin{figure*}[t]
  \centering
  \includegraphics[width=\textwidth]{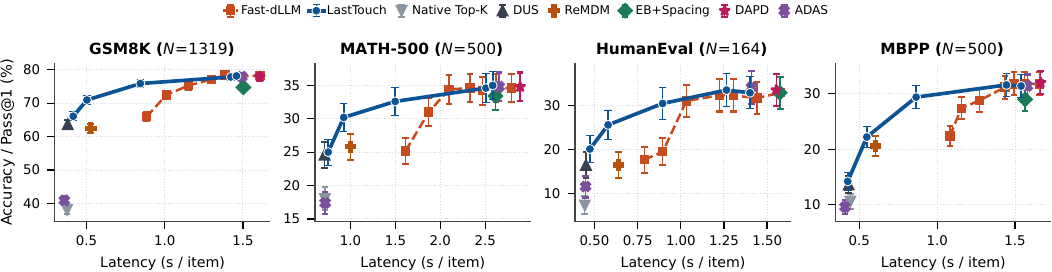}
  \vspace{-6pt}
  \caption{\textbf{Per-benchmark quality--latency curves on \texttt{LLaDA-8B} (mean $\pm 1$ SE).}}
  \label{fig:app-per-task-llada}
\end{figure*}

\Fig{fig:app-per-task-dream} and \Fig{fig:app-per-task-llada} disaggregate the macro frontiers of \Fig{fig:macro-frontier} across GSM8K, MATH-500, HumanEval, and MBPP under identical compacted block caching.
On both backbones, \methodres{} traces a smooth unified operating curve across fixed-budget ($T{\in}\{5,7,13\}$) and confidence-threshold ($\tau{\in}\{0.76,0.84\}$) regimes, opening a clear mid-budget gap over the full seven-point Fast-dLLM curve ($\tau{\in}[0.50, 0.95]$) as well as static grids and remasking baselines while matching near-ceiling baselines faster.

\subsection{Direct \methodres{} Component Ablations}
\label{app:ablations}

\Tab{tab:app-ablations} isolates each mechanism directly inside \methodres{}-Adapt ($T{=}5$) across paired math ($N{=}240$: $120$ GSM8K + $120$ MATH-500) and HumanEval ($N{=}164$) on both backbones.
Removing horizon dynamic programming collapses accuracy sharply across all four panels ($-7.32$ to $-37.92$ points).
Reliability gating ($\alpha^\star$) and value-sensitive perturbations outperform uncalibrated, raw-$QK$ attention, and static 1D-distance variants on three of four panels (all except \texttt{Dream-7B} math).
Disabling cross-block credit leaves accuracy unchanged on these short subsets because tightened $T{=}5$ admission already uses nearly all five steps per block, whereas setting $\beta_{\mathrm{lt}}{=}0$ releases slightly more tokens prior to the hard final flush (lifting \texttt{Dream-7B} math by $+4.16$ points while lowering \texttt{LLaDA-8B} math by $-0.42$ points), illustrating why reservation strength should scale with step slack (\Sec{sec:discussion}).

\begin{table*}[t]
\centering
\footnotesize
\setlength{\tabcolsep}{3.0pt}
\resizebox{\textwidth}{!}{%
\begin{tabular}{@{}l|cc|cc|cc|cc@{}}
\toprule
\multirow{2}{*}{\textbf{Direct \methodres{} Ablation ($T{=}5$)}} & \multicolumn{2}{c|}{\textbf{Dream Math} (240)} & \multicolumn{2}{c|}{\textbf{Dream HE} (164)} & \multicolumn{2}{c|}{\textbf{LLaDA Math} (240)} & \multicolumn{2}{c}{\textbf{LLaDA HE} (164)} \\
& Acc\% $\pm$ SE & NFE & Pass@1 $\pm$ SE & NFE & Acc\% $\pm$ SE & NFE & Pass@1 $\pm$ SE & NFE \\
\midrule
\rowcolor{oursbg} Full \methodres{}-Adapt ($T{=}5$) & 31.67\pmerr{3.00} & 18.67 & 18.29\pmerr{3.02} & 14.09 & 48.75\pmerr{3.23} & 34.76 & 20.12\pmerr{3.13} & 29.16 \\
\quad w/o Adaptive Credit & 31.67\pmerr{3.00} & 18.65 & 18.29\pmerr{3.02} & 14.02 & 48.75\pmerr{3.23} & 34.56 & 20.12\pmerr{3.13} & 28.23 \\
\quad w/o Horizon DP & 3.75\pmerr{1.23} & 21.03 & 3.66\pmerr{1.47} & 18.21 & 10.83\pmerr{2.01} & 33.49 & 12.80\pmerr{2.61} & 29.57 \\
\quad w/o Reliability Gate ($\alpha^\star$) & 31.67\pmerr{3.00} & 18.62 & 17.07\pmerr{2.94} & 13.56 & 47.92\pmerr{3.22} & 34.80 & 19.51\pmerr{3.09} & 29.12 \\
\quad w/ Raw $QK$ Attention & 35.83\pmerr{3.10} & 18.48 & 17.68\pmerr{2.98} & 13.77 & 47.08\pmerr{3.22} & 34.41 & 18.90\pmerr{3.06} & 28.19 \\
\quad w/ Static 1D Distance & 32.08\pmerr{3.01} & 18.56 & 17.68\pmerr{2.98} & 13.98 & 48.75\pmerr{3.23} & 35.42 & 16.46\pmerr{2.90} & 30.32 \\
\quad w/o Reservation ($\beta_{\mathrm{lt}}{=}0$) & 35.83\pmerr{3.10} & 17.96 & 18.90\pmerr{3.06} & 13.23 & 48.33\pmerr{3.23} & 33.40 & 21.34\pmerr{3.20} & 25.27 \\
\bottomrule
\end{tabular}}
\caption{\textbf{Direct component ablations on \methodres{}-Adapt ($T{=}5$) across \texttt{Dream-7B} and \texttt{LLaDA-8B} (mean $\pm$ 1 SE).} Removing horizon DP collapses accuracy across all four panels ($-7.32$ to $-37.92$ points); reliability gating and value-sensitive influence outperform uncalibrated, raw-$QK$, and 1D-distance variants on three of four panels, while setting $\beta_{\mathrm{lt}}{=}0$ reveals the tight-$T{=}5$ flush trade-off discussed in \Sec{sec:discussion}.}
\label{tab:app-ablations}
\end{table*}

\subsection{Direct \methodres{} Cache-Control Factorial}
\label{app:factorial}

To verify that compacted block KV caching does not distort scheduler comparisons, \Tab{tab:app-factorial} evaluates Native Top-$K$ ($T{=}5$), DUS, and \methodres{}-Adapt ($T{=}5$) directly in a paired $3{\times}2$ factorial ($N{=}192$ per backbone: $96$ GSM8K + $96$ MATH-500) with and without KV caching.
\methodres{}-Adapt achieves the highest accuracy under compacted caching on both backbones ($32.81\%$ on \texttt{Dream-7B}, $47.92\%$ on \texttt{LLaDA-8B}) and the highest pooled uncached accuracy ($48.44\%$ vs.\ $44.53\%$ DUS and $31.25\%$ Native) while using fewer forward passes than both baselines.

\begin{table}[H]
\centering
\scriptsize
\setlength{\tabcolsep}{2.2pt}
\renewcommand{\arraystretch}{0.92}
\resizebox{\tabonecolwidth}{!}{%
\begin{tabular}{@{}l|cc|cc@{}}
\toprule
\textbf{Method / Cache Mode} & \multicolumn{2}{c|}{\textbf{Dream} (192)} & \multicolumn{2}{c}{\textbf{LLaDA} (192)} \\
& Acc\% $\pm$ SE & NFE & Acc\% $\pm$ SE & NFE \\
\midrule
Native Top-$K$ ($T{=}5$), no cache & 22.40\pmerr{3.01} & 27.16 & 40.10\pmerr{3.54} & 35.44 \\
Native Top-$K$ ($T{=}5$), cached & 13.54\pmerr{2.47} & 22.55 & 31.77\pmerr{3.36} & 35.34 \\
DUS, no cache & 40.10\pmerr{3.54} & 21.95 & 48.96\pmerr{3.61} & 36.80 \\
DUS, cached & 30.73\pmerr{3.33} & 18.10 & 45.31\pmerr{3.59} & 36.43 \\
\rowcolor{oursbg} \methodres{}-Adapt ($T{=}5$), no cache & 38.54\pmerr{3.51} & 21.35 & 58.33\pmerr{3.56} & 34.82 \\
\rowcolor{oursbg} \methodres{}-Adapt ($T{=}5$), cached & 32.81\pmerr{3.39} & 17.80 & 47.92\pmerr{3.61} & 34.90 \\
\bottomrule
\end{tabular}}
\caption{\textbf{Direct \methodres{} $3{\times}2$ cache-control factorial on paired math items (mean $\pm$ 1 SE).} \methodres{}-Adapt leads both Native Top-$K$ and DUS under compacted block KV caching on both backbones while requiring fewer forward passes, and achieves the highest pooled uncached accuracy ($48.44\%$ vs.\ $44.53\%$ DUS and $31.25\%$ Native).}
\label{tab:app-factorial}
\end{table}

\subsection{Strictly-Causal Pre-Stop Perplexity}
\label{app:causal-ppl}

\Tab{tab:app-ppl} reports token-weighted strictly-causal pre-stop perplexity on our shared horizon-DP core (\methodfree{}) scored by a sequential teacher through each generation's first stop token, together with item-level bootstrap standard errors ($B{=}5{,}000$, seed~$0$).
Across both architectures, adaptive scheduling matches or lowers pre-stop perplexity relative to DUS and Native Top-$K$ at lower or matched evaluation budgets.

\begin{table}[H]
\centering
\scriptsize
\setlength{\tabcolsep}{2.4pt}
\renewcommand{\arraystretch}{0.92}
\resizebox{\tabonecolwidth}{!}{%
\begin{tabular}{@{}l|cc|cc@{}}
\toprule
\textbf{Method} & \multicolumn{2}{c|}{\textbf{Dream} (160)} & \multicolumn{2}{c}{\textbf{LLaDA} (160)} \\
& Pre-PPL $\pm$ SE & NFE & Pre-PPL $\pm$ SE & NFE \\
\midrule
Native Top-$K$ ($T{=}16$) & 1.28\pmerr{0.01} & 60.16 & 1.17\pmerr{0.01} & 113.50 \\
Native Top-$K$ ($T{=}8$) & 1.50\pmerr{0.02} & 30.56 & 1.32\pmerr{0.01} & 56.95 \\
DUS & 1.40\pmerr{0.01} & 19.46 & 1.25\pmerr{0.01} & 35.74 \\
Fast-dLLM ($\tau{=}0.90$) & 1.21\pmerr{0.01} & 57.40 & 1.11\pmerr{0.00} & 92.24 \\
EB-Sampler & 1.27\pmerr{0.01} & 33.28 & 1.20\pmerr{0.01} & 49.81 \\
EB+Spacing & 1.20\pmerr{0.01} & 62.51 & 1.14\pmerr{0.00} & 101.41 \\
\methodfree{} ($\lambda{=}0.6$) & 1.21\pmerr{0.01} & 50.02 & 1.12\pmerr{0.00} & 78.58 \\
\methodfree{} ($\lambda{=}2.5$) & 1.26\pmerr{0.01} & 33.75 & 1.16\pmerr{0.01} & 55.06 \\
\methodfree{} ($\lambda{=}8.0$) & 1.34\pmerr{0.01} & 22.95 & 1.21\pmerr{0.01} & 40.73 \\
\methodfree{} ($\lambda{=}22.0$) & 1.40\pmerr{0.01} & 18.08 & 1.24\pmerr{0.01} & 32.41 \\
\bottomrule
\end{tabular}}
\caption{\textbf{Strictly-causal pre-stop perplexity (lower is better; mean $\pm$ 1 bootstrap SE).} \methodfree{} matches or improves over DUS and Native Top-$K$ at lower or matched NFEs on both backbones.}
\label{tab:app-ppl}
\end{table}

\subsection{Depth Sensitivity and Full Four-Benchmark $B{=}64$ Scaling}
\label{app:generalization}

\Tab{tab:app-generalization} evaluates extraction-depth sensitivity for \methodres{} across $L \in \{n{-}8, n{-}4, n{-}2, n{-}1\}$ at $B{=}32$ on HumanEval ($N{=}164$).
High-accuracy Pass@1 stays completely invariant at $55.49\%$ across all four depths on \texttt{Dream-7B} and within $\pm 0.61$ points on \texttt{LLaDA-8B}, while ultra-fast $T{=}5$ accuracy peaks at the default layer $L{=}n{-}4$.

\begin{table}[H]
\centering
\scriptsize
\setlength{\tabcolsep}{2.0pt}
\renewcommand{\arraystretch}{0.92}
\resizebox{\tabonecolwidth}{!}{%
\begin{tabular}{@{}l|cc|cc@{}}
\toprule
\textbf{Extraction Depth (HumanEval, $B{=}32$)} & \multicolumn{2}{c|}{\textbf{Dream-7B}} & \multicolumn{2}{c}{\textbf{LLaDA-8B}} \\
& Pass@1 $\pm$ SE & s/q & Pass@1 $\pm$ SE & s/q \\
\midrule
\methodres{}-Pair ($T{=}5$, $L{=}n{-}8$) & 15.24\pmerr{2.81} & 0.29 & 18.29\pmerr{3.02} & 0.44 \\
\rowcolor{oursbg} \methodres{}-Pair ($T{=}5$, $L{=}n{-}4$, default) & 16.46\pmerr{2.90} & 0.29 & 19.51\pmerr{3.09} & 0.45 \\
\methodres{}-Pair ($T{=}5$, $L{=}n{-}2$) & 16.46\pmerr{2.90} & 0.29 & 18.29\pmerr{3.02} & 0.44 \\
\methodres{}-Pair ($T{=}5$, $L{=}n{-}1$) & 15.85\pmerr{2.85} & 0.30 & 19.51\pmerr{3.09} & 0.44 \\
\midrule
\methodres{}-Pair ($\tau{=}0.84$, $L{=}n{-}8$) & 55.49\pmerr{3.88} & 0.72 & 33.54\pmerr{3.69} & 1.40 \\
\rowcolor{oursbg} \methodres{}-Pair ($\tau{=}0.84$, $L{=}n{-}4$, default) & 55.49\pmerr{3.88} & 0.72 & 32.93\pmerr{3.67} & 1.38 \\
\methodres{}-Pair ($\tau{=}0.84$, $L{=}n{-}2$) & 55.49\pmerr{3.88} & 0.70 & 32.32\pmerr{3.65} & 1.36 \\
\methodres{}-Pair ($\tau{=}0.84$, $L{=}n{-}1$) & 55.49\pmerr{3.88} & 0.68 & 32.93\pmerr{3.67} & 1.30 \\
\bottomrule
\end{tabular}}
\caption{\textbf{Extraction-depth sensitivity ($L{\in}\{n{-}8, n{-}4, n{-}2, n{-}1\}$) on HumanEval ($N{=}164$, mean $\pm$ 1 SE).} \methodres{} remains stable across late internal depths on both backbones and peaks at default $L{=}n{-}4$ under $T{=}5$.}
\label{tab:app-generalization}
\end{table}

\Tab{tab:app-b64-full} scales the semi-autoregressive block width to $B{=}64$ across all four full benchmarks ($N{=}4{,}966$ items per backbone) with zero retuned constants.
Matching \Thm{thm:adaptive-sep}'s $\Omega(B)$ collision scaling, Native Top-$K$ ($T{=}6$) collapses sharply to $8.42\%$ macro accuracy on \texttt{Dream-7B} and $14.90\%$ on \texttt{LLaDA-8B}.
By contrast, \methodres{}-Adapt ($T{=}6$) outperforms both Native Top-$K$ ($+11.09$ and $+11.66$ macro points, pooled McNemar $p < 10^{-56}$) and DUS ($+1.66$ and $+2.01$ macro points, pooled $p \le 0.018$) on all eight benchmark--backbone pairs using fewer forward passes than DUS, while \methodres{}-Group ($T{=}13$) delivers $2.0$--$2.9\times$ lower latency than CB+Spacing and Fast-dLLM ($\tau{=}0.70$).

\begin{table*}[t]
\centering
\scriptsize
\setlength{\tabcolsep}{1.8pt}
\renewcommand{\arraystretch}{0.84}
\resizebox{\textwidth}{!}{%
\begin{tabular}{@{}l|cc|cc|cc|cc||ccc@{}}
\toprule
\multirow{2}{*}{\textbf{Method ($B{=}64$, zero retuning)}} & \multicolumn{2}{c|}{\textbf{GSM8K} (1,319)} & \multicolumn{2}{c|}{\textbf{MATH-500} (500)} & \multicolumn{2}{c|}{\textbf{HumanEval} (164)} & \multicolumn{2}{c||}{\textbf{MBPP} (500)} & \multicolumn{3}{c}{\textbf{Overall Avg}} \\
& Acc\% $\pm$ SE & s/q & Acc\% $\pm$ SE & s/q & Pass@1 $\pm$ SE & s/q & Pass@1 $\pm$ SE & s/q & Acc\% $\pm$ SE & NFE & Spd. \\
\midrule
\multicolumn{12}{@{}l@{}}{\textbf{\texttt{Dream-v0-Instruct-7B}} (same GPU within each benchmark; Spd.\ = mean within-task speedup vs.\ Fast-dLLM $\tau{=}0.90$)} \\
\midrule
\multicolumn{12}{@{}l@{}}{\emph{Ultra-Fast ($T{=}6$)}} \\
Native Top-$K$ ($T{=}6$) & 11.98\pmerr{0.89} & 0.17 & 2.80\pmerr{0.74} & 0.28 & 6.71\pmerr{1.95} & 0.39 & 12.20\pmerr{1.46} & 0.20 & 8.42\pmerr{0.68} & 11.68 & 4.59$\times$ \\
DUS ($B{=}64$) & 28.05\pmerr{1.24} & 0.18 & 13.60\pmerr{1.53} & 0.27 & 9.76\pmerr{2.32} & 0.30 & 20.00\pmerr{1.79} & 0.20 & 17.85\pmerr{0.88} & 10.54 & 4.83$\times$ \\
\rowcolor{oursbg} \methodres{}-Adapt ($T{=}6$) & \textbf{30.48\pmerr{1.27}} & 0.18 & \textbf{14.60\pmerr{1.58}} & 0.28 & \textbf{10.37\pmerr{2.38}} & 0.30 & \textbf{22.60\pmerr{1.87}} & 0.20 & \textbf{19.51\pmerr{0.91}} & 10.17 & 4.73$\times$ \\
\cmidrule{1-12}
\multicolumn{12}{@{}l@{}}{\emph{Mid / Near-Ceiling}} \\
\rowcolor{oursbg} \methodres{}-Group ($T{=}13$) & 46.47\pmerr{1.37} & 0.31 & 21.00\pmerr{1.82} & 0.48 & 34.76\pmerr{3.72} & 0.49 & 29.60\pmerr{2.04} & 0.30 & 32.96\pmerr{1.20} & 20.76 & 2.85$\times$ \\
CB+Spacing & 51.10\pmerr{1.38} & 0.67 & 29.40\pmerr{2.04} & 1.23 & 43.90\pmerr{3.88} & 0.81 & \textbf{39.40\pmerr{2.19}} & 0.51 & 40.95\pmerr{1.27} & 31.77 & 1.43$\times$ \\
Fast-dLLM ($\tau{=}0.70$) & 53.30\pmerr{1.37} & 0.71 & 35.40\pmerr{2.14} & 1.22 & 43.90\pmerr{3.88} & 0.70 & 39.00\pmerr{2.18} & 0.56 & 42.90\pmerr{1.28} & 30.43 & 1.43$\times$ \\
Fast-dLLM ($\tau{=}0.90$) & \textbf{59.82\pmerr{1.35}} & 1.06 & \textbf{38.00\pmerr{2.17}} & 1.60 & \textbf{50.00\pmerr{3.90}} & 1.03 & 39.00\pmerr{2.18} & 0.80 & \textbf{46.70\pmerr{1.29}} & 50.74 & 1.00$\times$ \\
\midrule
\multicolumn{12}{@{}l@{}}{\textbf{\texttt{LLaDA-8B-Instruct}} (same GPU within each benchmark; Spd.\ = mean within-task speedup vs.\ Fast-dLLM $\tau{=}0.90$)} \\
\midrule
\multicolumn{12}{@{}l@{}}{\emph{Ultra-Fast ($T{=}6$)}} \\
Native Top-$K$ ($T{=}6$) & 28.66\pmerr{1.25} & 0.55 & 14.20\pmerr{1.56} & 0.67 & 8.54\pmerr{2.18} & 0.43 & 8.20\pmerr{1.23} & 0.26 & 14.90\pmerr{0.80} & 19.43 & 5.32$\times$ \\
DUS ($B{=}64$) & 56.18\pmerr{1.37} & 0.57 & 22.80\pmerr{1.88} & 0.68 & 12.80\pmerr{2.61} & 0.44 & 6.40\pmerr{1.09} & 0.28 & 24.55\pmerr{0.91} & 20.42 & 5.09$\times$ \\
\rowcolor{oursbg} \methodres{}-Adapt ($T{=}6$) & \textbf{58.61\pmerr{1.36}} & 0.58 & \textbf{23.60\pmerr{1.90}} & 0.70 & \textbf{14.63\pmerr{2.76}} & 0.49 & \textbf{9.40\pmerr{1.31}} & 0.29 & \textbf{26.56\pmerr{0.96}} & 19.77 & 4.88$\times$ \\
\cmidrule{1-12}
\multicolumn{12}{@{}l@{}}{\emph{Mid / Near-Ceiling}} \\
\rowcolor{oursbg} \methodres{}-Group ($T{=}13$) & 71.65\pmerr{1.24} & 1.04 & 31.80\pmerr{2.08} & 1.24 & 22.56\pmerr{3.26} & 0.81 & 22.40\pmerr{1.86} & 0.48 & 37.10\pmerr{1.12} & 36.24 & 2.84$\times$ \\
CB+Spacing & 75.28\pmerr{1.19} & 2.20 & 28.60\pmerr{2.02} & 2.94 & 29.88\pmerr{3.57} & 1.55 & 28.20\pmerr{2.01} & 1.41 & 40.49\pmerr{1.18} & 57.78 & 1.24$\times$ \\
Fast-dLLM ($\tau{=}0.70$) & 75.82\pmerr{1.18} & 2.03 & 32.00\pmerr{2.09} & 2.72 & 29.27\pmerr{3.55} & 1.58 & 32.00\pmerr{2.09} & 1.23 & 42.27\pmerr{1.19} & 50.00 & 1.32$\times$ \\
Fast-dLLM ($\tau{=}0.90$) & \textbf{79.08\pmerr{1.12}} & 2.83 & \textbf{34.80\pmerr{2.13}} & 3.63 & \textbf{34.15\pmerr{3.70}} & 2.17 & \textbf{32.40\pmerr{2.09}} & 1.45 & \textbf{45.11\pmerr{1.22}} & 76.16 & 1.00$\times$ \\
\bottomrule
\end{tabular}}
\caption{\textbf{Full four-benchmark wider-block scaling ($B{=}64$, $N{=}4{,}966$ items, zero retuned constants; mean $\pm$ 1 SE).} Native Top-$K$ collapses sharply at $B{=}64$ (matching \Thm{thm:adaptive-sep}'s $\Omega(B)$ collision scaling), whereas \methodres{}-Adapt ($T{=}6$) surpasses both Native Top-$K$ and DUS across benchmarks with fewer forward passes, and \methodres{}-Group ($T{=}13$) delivers $2.0$--$2.9\times$ lower latency than CB+Spacing and Fast-dLLM ($\tau{=}0.70$).}
\label{tab:app-b64-full}
\end{table*}

\raggedbottom
\subsection{Active-to-Active Shuffled-Influence Controls}
\label{app:causal-control}

\Tab{tab:app-causal-control} disaggregates the matched-budget active-to-active shuffled-influence control across all four benchmarks on both \texttt{Dream-7B} and \texttt{LLaDA-8B} at $T{=}5$ and $\tau{=}0.84$.
Because permutations act strictly within the active masked subset $M_t$, the control preserves the exact edge multiset and deferral scale while breaking the true layer-$(n{-}4)$ source-to-target routing.

\begin{table}[H]
\centering
\scriptsize
\setlength{\tabcolsep}{2.0pt}
\renewcommand{\arraystretch}{0.92}
\resizebox{\tabonecolwidth}{!}{%
\begin{tabular}{@{}l|cc|cc@{}}
\toprule
\multirow{2}{*}{\textbf{Benchmark}} & \multicolumn{2}{c|}{\textbf{Ultra-Fast ($T{=}5$)}} & \multicolumn{2}{c}{\textbf{Near-Ceiling ($\tau{=}0.84$)}} \\
& \methodres{}-Pair & Shuffled & \methodres{}-Pair & Shuffled \\
\midrule
\multicolumn{5}{@{}l@{}}{\textbf{\texttt{Dream-7B}}} \\
GSM8K & 45.11\pmerr{1.37} & 45.56\pmerr{1.37} & 71.80\pmerr{1.24} & 71.04\pmerr{1.25} \\
MATH-500 & 18.00\pmerr{1.72} & 17.20\pmerr{1.69} & 41.40\pmerr{2.20} & 41.00\pmerr{2.20} \\
HumanEval & 16.46\pmerr{2.90} & 17.07\pmerr{2.94} & 55.49\pmerr{3.88} & 56.10\pmerr{3.88} \\
MBPP & 23.60\pmerr{1.90} & 24.60\pmerr{1.93} & 52.80\pmerr{2.23} & 52.60\pmerr{2.23} \\
\cmidrule{1-5}
\rowcolor{oursbg} \textbf{Overall Avg} & 25.79\pmerr{1.03} & \textbf{26.11\pmerr{1.03}} & \textbf{55.37\pmerr{1.29}} & 55.18\pmerr{1.28} \\
\midrule
\multicolumn{5}{@{}l@{}}{\textbf{\texttt{LLaDA-8B}}} \\
GSM8K & 64.97\pmerr{1.31} & 64.90\pmerr{1.31} & 78.17\pmerr{1.14} & 78.62\pmerr{1.13} \\
MATH-500 & 27.40\pmerr{1.99} & 25.20\pmerr{1.94} & 35.00\pmerr{2.13} & 33.80\pmerr{2.12} \\
HumanEval & 19.51\pmerr{3.09} & 17.68\pmerr{2.98} & 32.93\pmerr{3.67} & 32.32\pmerr{3.65} \\
MBPP & 15.20\pmerr{1.61} & 15.00\pmerr{1.60} & 31.40\pmerr{2.08} & 31.40\pmerr{2.08} \\
\cmidrule{1-5}
\rowcolor{oursbg} \textbf{Overall Avg} & \textbf{31.77\pmerr{1.06}} & 30.70\pmerr{1.03} & \textbf{44.37\pmerr{1.21}} & 44.03\pmerr{1.21} \\
\bottomrule
\end{tabular}}
\caption{\textbf{Active-to-active shuffled-influence controls across all benchmarks (mean $\pm$ 1 SE).} Permuting layer-$(n{-}4)$ edges across active masked slots preserves the edge multiset and budget while removing true routing; true routing lifts macro accuracy on both models at $\tau{=}0.84$ and by $+1.08$ points on \texttt{LLaDA-8B} at $T{=}5$, while matching the saturated \texttt{Dream-7B} $T{=}5$ pool.}
\label{tab:app-causal-control}
\end{table}

\end{document}